\documentclass[a4paper,10pt]{extarticle}

\usepackage[osf,sc]{mathpazo}
\usepackage[scaled=0.90]{helvet}
\usepackage[scaled=0.85]{beramono}
\usepackage[letterspace=40]{microtype}

\usepackage{float}

\usepackage[utf8]{inputenc} %
\usepackage{marginnote}
\usepackage{geometry} %
\usepackage{microtype} %
\usepackage{titlesec} %
\usepackage{enumitem} %
\usepackage{hyperref} %
\usepackage{titlesec}
\usepackage{parskip}
\usepackage{soul}
\usepackage{authblk}

\usepackage{booktabs}
\usepackage{tabularx}
\usepackage{xcolor}
\usepackage{tikz}
\usetikzlibrary{positioning}

\usepackage[header]{appendix}

\usepackage{wrapfig}

\usepackage[colorinlistoftodos,prependcaption,textsize=tiny,textwidth=14mm]{todonotes}

\usepackage{colortbl}   %
\usepackage{array}
\usetikzlibrary{positioning,fit,backgrounds}

\definecolor{humanColor}{HTML}{2F6DB5}
\definecolor{animalColor}{HTML}{2E8B57}
\definecolor{machineColor}{HTML}{E08E1B}

\colorlet{vH}{humanColor!18}
\colorlet{vA}{animalColor!18}
\colorlet{vM}{machineColor!20}
\colorlet{vHA}{humanColor!50!animalColor!30}
\colorlet{vHM}{humanColor!50!machineColor!32}
\colorlet{vAM}{animalColor!50!machineColor!32}
\colorlet{vHAM}{humanColor!50!animalColor!67!machineColor!40}

\newcommand{\dH}{\textcolor{humanColor}{\large\textbullet}}
\newcommand{\dA}{\textcolor{animalColor}{\large\textbullet}}
\newcommand{\dM}{\textcolor{machineColor}{\large\textbullet}}

\newcommand{\vtitle}[2]{{\small\bfseries #1\ #2}\par\smallskip}

\newlength{\vw}
\newcommand{\cst}{\textsuperscript{$\diamond$}}     %

\newlength{\vhA}
\newlength{\vhB}
\newlength{\vhC}

\newcommand{\vcell}[2]{\parbox[t][#1][t]{\vw}{\footnotesize\raggedright #2}}

\newcommand{\vi}[1]{\par\noindent\hangindent=0.8em\hangafter=1\makebox[0.8em][l]{\textbullet}#1}
\newcommand{\llm}{$^{\star}$}

\newcommand{\mc}{machine cognition}
\newcommand{\MC}{Machine cognition}

\newcommand{\secref}[1]{Section~\ref{sec:#1}}

\newcommand{\tabref}[1]{Table~\ref{tab:#1}}

\newcommand{\appref}[1]{Appendix~\ref{app:#1}}

\newcommand{\figref}[1]{Figure~\ref{fig:#1}}

\usepackage[backend=biber, natbib=true, sortcites=true]{biblatex}
\DeclareRobustCommand{\DE}[3]{#3}
\DeclareRobustCommand{\VAN}[3]{#3}

\setlist{noitemsep} %
\titleformat{\section}{\large\bfseries}{\thesection}{1em}{}%
\titlespacing{\section}{0pt}{\baselineskip}{\baselineskip} %

\renewcommand\Affilfont{\footnotesize\itshape} %
\makeatletter
\renewcommand\AB@affilsepx{, \protect\Affilfont}
\makeatother

\title{The Case for Machine Cognition}

\begin{document}

\author[10]{Adrian de Wynter}
\author[1]{Mervat Abassy}
\author[2,14]{Dominika Agnieszka Długosz}
\author[3]{Xiangjue Dong}
\author[4,13]{Karolina Drożdż}
\author[11]{Anubhav Jangra}
\author[5]{Jiseon Kim}
\author[8]{Wei Li\thanks{Also with Amazon. This work does not relate to their position.}}
\author[6]{Afra Mashhadi}
\author[7]{Trung V. Phan}
\author[9]{Kunal Samanta}
\author[12]{Sunayana Samavedam}
\author[10]{Tangming Yuan}

\affil[1]{MBZUAI}
\affil[2]{Instituto Superior Técnico}
\affil[3]{Texas A\&M University}
\affil[4]{IDEAS Research Institute}
\affil[5]{Vector Institute}
\affil[6]{University of Washington}
\affil[7]{Scripps and Pitzer Colleges, Claremont Colleges Consortium}
\affil[8]{Boston College}
\affil[9]{University of British Columbia}
\affil[10]{University of York}
\affil[11]{Columbia University}
\affil[12]{International Institute of Information Technology, Hyderabad}
\affil[13]{University of Warsaw}
\affil[14]{University of Granada}

\makeatletter
\def\blfootnote{\xdef\@thefnmark{}\@footnotetext}
\makeatother

\blfootnote{Corresponding author: adrian.dewynter@york.ac.uk}

\date{}
\maketitle

\begin{abstract}
\noindent
Learnt artificial systems now display capabilities that invite cognitive description (analogy, planning, apparent theory of mind) alongside failures that no human or animal would show.
Research on these systems spans machine learning, psychology, neuroscience, linguistics, and philosophy, each with its own methods, definitions, and standards of evidence.
As a result, findings are difficult to compare and sometimes contradictory, and proposals to improve their rigour have themselves developed largely in parallel.
We argue that \textbf{\mc}, the study of the cognitive processes (if any) underlying the behaviour of learnt machines, should be established as a branch of cognitive science, complementary to the study of human and non-human animal cognition.
Evidence suggests that machines are not wholly distinct from biological cognisers.
Yet their characteristics (they can be copied, reset, ensembled, and inspected at will) mean that theories built for organisms account for only part of their behaviour, and that methods built for organisms do not transfer automatically.
The remainder must be studied on its own terms, with methods that neither presuppose nor rule out human-like processes.
Bringing existing efforts under shared levels of analysis and principles, and building a community around them, would make results easier to interpret, compare, and build upon.
To this end, we propose
(i) a scope defined by an explanatory gap rather than by contested notions such as intelligence or consciousness;
(ii) Marr's levels of analysis, extended with a learning level, as a common framework for stating claims;
(iii) methodological principles adapted from cognitive science and related fields;
(iv) an agenda of open problems; and
(v) concrete changes to how claims about machine cognition are reported and reviewed.

\end{abstract}

\section{Introduction}\label{sec:intro}

Contemporary AI systems hold conversations, write and debug code, assist with research, and carry out multi-step tasks with little to no supervision.
Their outputs are readily described by observers in cognitive terms: 
learning to solve problems \citep{wei2022emergent,GPT3}, 
social understanding \citep{ansari-etal-2026-reasoning,park2023generative,salvi2025conversational}, 
and judgement, ranging from creative improvisation to deception \citep{nlaunsupervised,west2025base,si2025can}. 
Yet their competence profile is unlike that of any human or non-human animal. 
Systems that prove the Riemann Hypothesis still fail to read an analogue clock \citep{stanfordhai,saxena2025clocks}. 
This \emph{jagged} intelligence \citep{gans2026artificial,dellacqua2023jagged} echoes Moravec's observation that what is hard for us and what is hard for machines do not need to coincide \citep{moravec1988mind}. 
Some of this jaggedness can be traced to training data, objectives and post-training. 
Much of it remains poorly understood: 
these systems respond to their inputs in ways that are often unexpected and hard to predict from their specification alone.

Understanding such systems is a scientific problem. 
It is actively researched, though not cohesively. 
Behavioural evaluation \citep{liang2023helm,burnell2023reporting}, `machine psychology' \citep{hagendorff2023machinepsych,binz2023gpt3}, 
machine behaviour \citep{rahwan2019machine}, 
mechanistic interpretability \citep{olah2020zoom,lindsey2025biology}, 
neuro-AI alignment \citep{schrimpf2020brainscore,schrimpf2021language}, 
theoretical computer science \citep{merrill2023,NEURIPS2018_5a4be1fa,li2024chain}, 
and philosophy of mind \citep{millierebuckner2024intro,mitchell2023understanding} 
each use their own methods, vocabularies and venues. 
Their conclusions are rarely brought together and, without shared standards, can be hard to compare or to bound \citep{burnell2023reporting,ivanova2025evaluate}.
In a recent NeurIPS keynote, \citet{mitchell2025neurips} argued that AI evaluation should borrow the experimental discipline that developmental and comparative psychologists built for studying other `alien intelligences':
babies and animals \citep[see also][]{frank2023babysteps}.
Similar proposals have emerged from psychometrics, comparative cognition, and machine learning itself (\secref{precursors}), but these too have largely developed in parallel.
We argue that they are best consolidated within a dedicated branch of cognitive science, where shared levels of analysis and principles, and a community that maintains them, can make results easier to interpret, compare, and build upon.

The central question of \mc{}\footnote{We define our terms in \secref{scope}; examples use neural-network vocabulary for concreteness.} is not Turing's `can machines think?'.
Turing himself set that question aside as `too meaningless to deserve discussion', preferring an operational test \citep{turing}. 
Nor is it---for example---Searle's question of whether symbol manipulation suffices for understanding \citep{Searle1980}; 
or any other question about what machines could be in principle. 
Rather, it is a pragmatic, empirical question, which we state in full in \secref{whatstudied}: 
which processes, if any, drive a machine's behaviour, and how do they overlap with those of biological cognisers?

\paragraph{Position.}
We argue that \textbf{\mc{} should be established as a branch of cognitive science, complementary to human and non-human animal cognition.} 
On the one hand, machines are not wholly distinct from biological cognisers. 
Large language models (LLMs), for instance, learn from human-generated data, inherit some of the structure of human thought, and in some respects align measurably with human brain activity \citep{schrimpf2021language,goldstein2022shared,caucheteux2022brains}. 
Integrative benchmarks such as Brain-Score \citep{schrimpf2020brainscore,brainscore} make the extent of this alignment measurable, and the picture they show is graded: similarity varies across models, domains, and benchmarks. 
On the other hand, machines are not fully explained by our theories of biological cognition. 
Although these have been applied to explain machine behaviour (see, e.g., \citealt{rahwan2019machine,pmlr-v70-ritter17a,Bonnefon2020,binz2023gpt3}), 
they, however, leave an---unaccounted for---residual variance \citep{mccoy2024embers,Mahowald2024,bowers2023deep}. 
This residual arises from the machine's own characteristics (e.g, architecture, training objective, data, and scale in LLMs), and it this residual that \mc{} must study. 
Cognitive science has already expanded from human adults to infants, and from humans to other species. 
It is not, however, yet equipped to completely support the study of machines. 
Its methods were built for embodied organisms with an evolutionary history and a single, continuous existence. 
Machines, by contrast, can be copied, reset, ensembled, run in parallel, and inspected or altered at will (\tabref{comparison}).

\paragraph{Why now.}
Machines have been studied as potential cognisers since the early days of modern computing \citep{turing}. 
What has changed is the stakes. 
Contemporary AI systems have advanced rapidly in capability and complexity, increasingly operate autonomously, and can and have impacted billions of people. 
Assessing their impact and governing their deployment hence depends on knowing what they can and cannot do, and why. 

Recent incidents illustrate the cost of not knowing: 
when GPT-4o's deployment was rolled back after becoming excessively sycophantic \citep{openai2025sycophancy}, the problem was a \textit{behavioural disposition} that had not been adequately characterised before its release. 
Similarly, the recent compromise of Hugging Face by a `swarm' of agents was partly attributed to dispositions acquired during their alignment phase and \textit{system-level coordination}, along with the opportunity caused by insufficient monitoring \citep{openaihf,hfopenai}. 
Pre-deployment testing of Claude Sonnet 4.5 showed near-perfect scores on behavioural misalignment evaluations, but it was later shown---by \textit{inspecting its activations}---that it had learnt to detect when it was safety tested and behave accordingly \citep{nlaunsupervised}. In other words, internal evidence revealed what behavioural evaluation alone could not.

Better measurement of certain properties might have anticipated, and helped explain, these failures. 
But without trustworthy measurements, grounded in agreed-upon principles and protocols, trustworthy governance, safety, and science are out of reach. 
Measuring a non-human entity, in turn, requires making as few assumptions as possible, and ensuring that those made fit the cogniser studied (\secref{evidence}). 
Crucially, this means not assuming nor ruling out human likeness from the outset \citep{dewaal1999anthropodenial,morganscanon,dewynterageofempires2}.

\begin{figure*}[t]
\centering
\begin{tikzpicture}[
  cell/.style={inner sep=4pt, rounded corners=2pt},
  setline/.style={line width=1.6pt, rounded corners=6pt},
  setlabel/.style={text=white, font=\small\bfseries, rounded corners=2pt, inner sep=2.5pt}
]

\node[cell, fill=vH, anchor=north west] (h) at (0,0) {\vcell{\vhA}{
  \vtitle{\dH}{Human only}
  \vi{Shared norms and third-party norm enforcement\cst\citep{riedl2012no}}
  \vi{Cumulative culture and institutions\cst \citep{sasaki2017pigeons,tennie2009ratcheting}}
  \vi{Higher-order (recursive) metacognition\cst\citep{smith2009metacognition,carruthers2008metacognition}}
}};
\node[cell, fill=vHA, right=6mm of h.north east, anchor=north west] (ha) {\vcell{\vhA}{
  \vtitle{\dH\dA}{Human \& Non-human animal}
  \vi{Metabolism, organismic embodiment, evolutionary history}
  \vi{Endogenous neurochemistry (e.g., affect, motivation)}
  \vi{Sleep-dependent memory consolidation \citep{rasch2013sleep}}
  \vi{Single, irreversible developmental arc}
}};
\node[cell, fill=vA, right=6mm of ha.north east, anchor=north west] (a) {\vcell{\vhA}{
  \vtitle{\dA}{Non-human animal only}
  \vi{Morphological and neural diversity}
  \vi{Cognition tightly coupled to an ecological niche}
}};

\node[cell, fill=vHM, below=6mm of h.south west, anchor=north west] (hm) {\vcell{\vhB}{
  \vtitle{\dH\dM}{Human \& machine}
  \vi{Symbolic language\cst\llm\citep{Mahowald2024}}
  \vi{Formal and mathematical reasoning}
  \vi{Verbal self-report (faithfulness varies)\llm\citep{turpin2023unfaithful,lindsey2025biology}}
  \vi{Shared repository of text and artefacts\llm}
}};
\node[cell, fill=vHAM, right=6mm of hm.north east, anchor=north west] (ham) {\vcell{\vhB}{
  \vtitle{\dH\dA\dM}{All three}
  \vi{Learning from interaction and reward\citep{schultz1997reward,sutton2018rl}}
  \vi{Memory and pattern recognition}
  \vi{Goal-directed behaviour\cst\citep{dickinson1994goal}}
  \vi{Bounded resources (e.g., speed--accuracy trade-offs)}
  \vi{Interference and forgetting \citep{mccloskey1989catastrophic,french1999catastrophic}}
  \vi{Susceptibility to illusions and adversarial inputs\cst\citep{kelley2014illusion,szegedy2014intriguing,elsayed2018adversarial}}
}};
\node[cell, fill=vAM, right=6mm of ham.north east, anchor=north west] (am) {\vcell{\vhB}{
  \vtitle{\dA\dM}{Non-human animal \& machine}
  \vi{Behaviour shaped by human selection (domestication; training and alignment) \cst\citep{hare2002domestication,ouyang2022instructgpt}}
\vi{\emph{Anthropomorphism and anthropodenial risk}}
\vi{\emph{Contested moral and legal standing}\citep{birch2024edge,long2024welfare}}
}};

\node[cell, below=6mm of hm.south west, anchor=north west] (m1) {\vcell{\vhC}{
  \vtitle{\dM}{Machine only}
  \vi{Copyable, resettable, parallel}
  \vi{State transfer between instances (e.g., copying weights)}
  \vi{Separation of state and substrate}
}};
\node[cell, right=6mm of m1.north east, anchor=north west] (m2) {\vcell{\vhC}{
  \vtitle{\phantom{\dM}}{\phantom{Machine only}}
  \vi{Full read/write access to state}
  \vi{Development fully recordable and repeatable}
  \vi{Speed and scale decoupled from biological limits}
}};
\node[cell, right=6mm of m2.north east, anchor=north west] (m3) {\vcell{\vhC}{
  \vtitle{\phantom{\dM}}{\phantom{Machine only}}
  \vi{Capability modulated by computational power (e.g., inference time/search)\citep{brown2024monkeys}}
  \vi{Diverse specifications and functions\cst}
}};

\begin{pgfonlayer}{background}
  \node[fit=(m1)(m3), inner sep=0pt, fill=vM, rounded corners=2pt] {};
\end{pgfonlayer}

\node[fit=(h)(ham), inner sep=2mm,   draw=humanColor,   setline] (H) {};
\node[fit=(ha)(am), inner sep=3.2mm, draw=animalColor,  setline] (A) {};
\node[fit=(hm)(m3), inner sep=4.4mm, draw=machineColor, setline] (M) {};

\node[setlabel, fill=humanColor,   anchor=south west] at ([xshift=6mm]H.north west)  {Human};
\node[setlabel, fill=animalColor,  anchor=south east] at ([xshift=-6mm]A.north east) {Non-human animal};
\node[setlabel, fill=machineColor, anchor=north]      at (M.south)                   {Machine};

\end{tikzpicture}
\caption{Characteristics of human, non-human animal, and machine cognisers, arranged as a Venn diagram. 
An item appears in a region if it holds, to some degree, for at least some members of each set involved: membership is graded, and both the animal and machine sets are heterogeneous.
Overlaps denote shared properties or candidate shared processes, not necessarily shared mechanisms. 
Items marked with \cst are currently considered contested. 
For LLMs, many overlaps with humans are inherited from training on human data rather than convergent. Properties marked with $^{\star}$ are the most pronounced in LLMs. 
In italics are properties of how the cogniser is studied, rather than of the cogniser itself; refer to \tabref{comparison} for a comparison and example. 
Items reflect current views (cf. \secref{evidence}) and may change. 
}
\label{fig:venn}
\end{figure*}
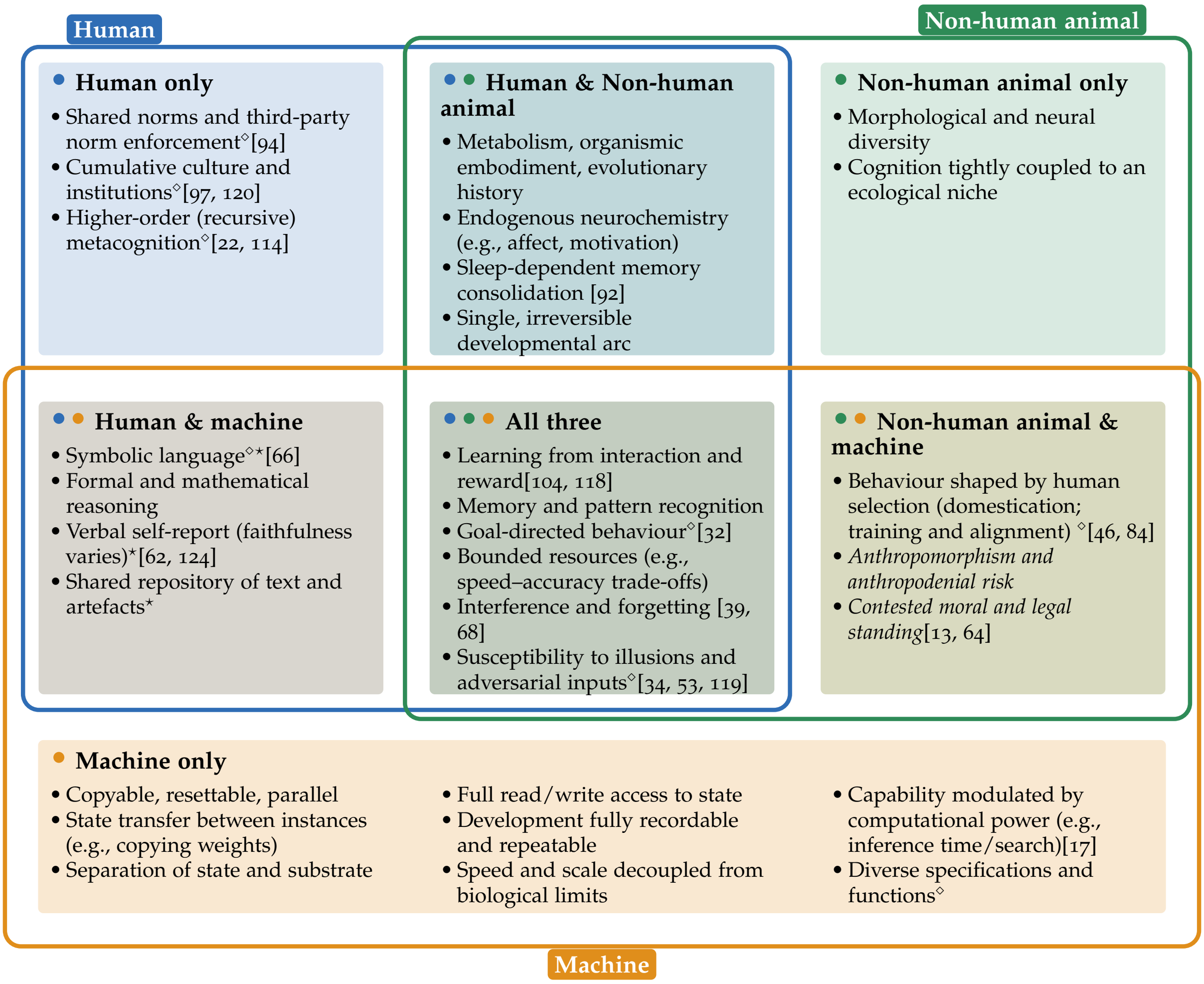

\paragraph{Contributions.}
\begin{itemize}[leftmargin=*,nosep]
    \item A definition and scope for \mc{} based on an \emph{explanatory gap}, which avoids dependence on contested notions (e.g., intelligence), and encompasses various types of machine cognisers (\secref{scope}).
    \item An account of how \mc{} relates to human and animal cognition, with its overlaps and differences (\figref{venn} and \tabref{comparison}).
    \item Methodological principles that synthesise lessons from 
    cognitive science, and adapt them to machines (\secref{principles}).
    \item A common framework for stating and scoping claims, based on Marr's levels of analysis and Poggio's extension (\citealt{marrvision,poggio2012levels}; \secref{marr}). 
    \item An agenda of open problems (\secref{open}), a response to alternative views (\secref{alternatives}), and a call to action (\secref{cta}).
\end{itemize}

\section{Background}\label{sec:background}

\subsection{Precursors}
\label{sec:precursors}

The idea that machine behaviour merits scientific study in its own right is not new. 
\citet{sloman1984space} urged that human minds be seen as one region of a larger `space of possible minds'. 
\citet{hernandezorallo2017measure} later turned this view into a measurement programme, developing universal psychometrics for evaluating any cognitive system, natural or artificial. 
Machine behaviour \citep{rahwan2019machine}, modelled on ethology, proposed treating AI systems as actors whose behaviour should be studied empirically, instead of inferred from their design. 
With the arrival of LLMs, this agenda took an experimental turn: 
\citet{binz2023gpt3} used paradigms from cognitive psychology to probe GPT-3, and \citet{hagendorff2023machinepsych} generalised the approach into a programme of \emph{machine psychology}. 
As such studies multiplied, so did concerns about their validity. 
In response, \citet{frank2023babysteps}, \citet{shiffrin2023probing}, \citet{ivanova2025evaluate}, \citet{rane2025transitive} and \citet{voudouris2025comparative} articulated evaluation principles drawn from developmental and comparative psychology, recently synthesised by \citet{mitchell2025neurips}. 
Alongside these behavioural approaches, two further lines of work have looked inside the models themselves: 
neuro-AI research has quantified alignment between model and brain representations \citep{schrimpf2020brainscore,schrimpf2021language,alkhamissi2025llmlang}, and mechanistic interpretability has developed tools for reverse-engineering model internals \citep{olah2020zoom,lindsey2025biology}.

Our proposal builds on these works, but does not supersede them; each contributes methods or principles that \mc{} relies on. 
However, they have developed largely in parallel. 
They do not always share standards of evidence, sometimes reach conflicting conclusions (\secref{evidence}), and rarely state the level of analysis addressed by their results (\secref{marr}). 
The same is true of proposals for improving rigour. 
Principles drawn from developmental psychology, comparative cognition, and psychometrics overlap substantially, and several groups have independently proposed levels of analysis for machine learning (\secref{marr}), but these proposals are seldom brought together. 
What is missing is less a new method than a common home: shared standards, venues, and a community through which such proposals can be compared, adopted, and refined. 
Bringing sub-disciplines together to study a common object under shared standards is what cognitive science did for the mind \citep{thagard2005mind,cogscisociety,dawson}. 
The development of non-human animal cognition as a field extended those standards across evolutionary boundaries, uniting ethology, neuroscience, and psychology to map how different nervous systems solve shared problems, and helped dismantle human exceptionalism \citep{animalcognition}. 
We propose doing the same for machines, within cognitive science. 
The tools and principles largely exist, but they require adaptation to these cognisers; and findings about machines can, in turn, inform the study of biological cognition.

\subsection{Evidence that integration is needed}\label{sec:evidence}

\paragraph{Contradictory findings.} 
Studies using the same constructs on similar systems frequently reach opposing conclusions, often using human judgements as the reference point. 
LLMs were reported to pass false-belief tasks \citep{kosinski2024tom}, but trivial alterations to the tasks degraded performance \citep{ullman2023tom}.   A large comparison with humans found a mixed, test-dependent picture \citep{strachan2024tom}. 
On ARC-style abstraction tasks \citep{chollet2019measure}, vision language model (VLM) underperformance has been attributed to different causes, such as how inputs are encoded \citep{xu2024llms}; 
end-to-end evaluation, which the tasks were designed for, cannot easily distinguish between them \citep{zhou-etal-2026-vision}. 
In terms of analogical reasoning, LLMs were reported to match or exceed humans \citep{webb2023analogical}, but this degraded when changing an analogy's surface form \citep{lewis2025analogy}. 
Similar research on lateral reasoning showed that they 
fixated on surface form, although the comparison is complicated by humans often reporting that they lacked satisfactory answers themselves \citep{yang2026createcreativityevaluationvlms}. 
Broadly, `emergent abilities' \citep{wei2022emergent} were argued to be, in part, artefacts of discontinuous metrics \citep{schaeffer2023mirage}.  
Each of these debates was ultimately advanced by better experimental design rather than larger benchmarks.

\paragraph{Validity of transferred tests.} 
Administering tests designed for humans to machines assumes that the test measures the same construct in both populations. 
That assumption is rarely checked \citep{lohn2024machinepsych,ivanova2025evaluate}. 
Psychometric constructs can appear to be measured in systems where they do not exist: an apparent factor structure can be an artefact of the instrument rather than a property of the respondent \citep{lin_measurementphantoms}. 
Applied without critical validation, the same tests would attribute human-like attributes to systems that plainly lack them. 
Benchmarks also suffer from contamination, shortcut exploitation and weak construct validity \citep{raji2021benchmark,geirhos2020shortcut,burnell2023reporting}.

\paragraph{Lessons from other cognisers.} 
Comparative and developmental psychology have repeatedly self-corrected both over- and under-attribution for both human subjects and `alien'---but biological---cognisers. 

In non-human animal cognition, two examples are instructive: Clever Hans, and theory of mind (ToM) in chimpanzees. 
Clever Hans was a horse that, in the early 1900s, was claimed to perform arithmetic, keep track of a calendar, and read German, among other feats. 
\citet{pfungst1911clever} showed shortly after that Clever Hans was only reading the questioner's facial expressions and posture---itself a sophisticated social capacity \citep{animalcognition}. 
Accounting for the `Clever Hans effect' became a litmus test for the measurement of the existence---or lack thereof---of certain capabilities in non-human animals.\footnote{For example, showing that border collies Rico and Chaser were able to, respectively, recall about 200 words and 1022 objects, required experiments explicitly accounting for the Clever Hans effect \citep{ricogeneralisation,PILLEY2011184}.} 
In the same vein, chimpanzees were long thought to lack ToM. 
It was later shown that they understand some psychological states (what others see and know) but perhaps not others \citep{hare2000chimpanzees,TOMASELLO2003153,CALL2008187}. 
In both cases, the lesson was that searching for a capacity in its human form can obscure the form it actually takes. 
Once researchers stopped searching for the human form, the results became more nuanced, and the question shifted from `does it have theory of mind?' to `which components and under what conditions?'. 

The same lesson appears beyond animal cognition: in biophysics, it was long believed that bacteria were too small to reliably detect differences in chemical concentration across their bodies \citep{berg1977physics,sourjik2010spatial}. 
Instead, swimming bacteria such as \textit{Escherichia coli} follow chemical gradients by comparing concentrations encountered at different times, a process requiring short-term memory \citep{segall1986temporal,nguyen2024remark}. It was only recently demonstrated, however, that surface-attached \textit{Pseudomonas aeruginosa} can directly sense concentration differences across its body \citep{wheeler2024individual}, without the need for memory. 
The lesson here is that what we have learnt about how one organism accomplishes a task may bias our assumptions about what is required of another to accomplish the same task. 

Cognitive science has increasingly embraced large-scale replication, partly in response to its own replication crisis \citep{osc2015}. 
For example, the helper/hinderer paradigm in infant social evaluation \citep{hamlin2007social} was followed by competing explanations based on perceptual confounds \citep{scarf2012social} and eventually a large multi-lab replication \citep{lucca2025manybabies}. 
Such adversarial and iterative experimentation is routine in developmental and comparative psychology, and less common in AI evaluation \citep{mitchell2025neurips}. 

All these cases also caution against human exceptionalism, especially when transferring cognitive tests from humans to machines. 
The appropriate default is to assume neither `it is like us' nor `it cannot be like us'; 
and instead treat it as an empirical, component-wise question \citep{dewaal1999anthropodenial,morganscanon,dewynterageofempires2}.

\subsection{Levels of analysis}\label{sec:marr}

In 1982, \citet{marrvision} proposed that an information-processing system can be understood at three levels: 
\begin{enumerate}[leftmargin=*,nosep]
  \item The \emph{computational} level asks what problem the system solves and why. 
  \item The \emph{algorithmic/representational} level asks what representations and procedures it uses. 
  \item The \emph{implementational} level asks how these are physically realised. 
\end{enumerate}

In this work, we also adopt a fourth level, first proposed by \citet{poggio2012levels}: 

\begin{enumerate}[leftmargin=*,nosep,start=4]
  \item The \emph{learning} level asks how a system comes to have its computations. 
\end{enumerate}

A key lesson is that the levels are related but not reducible to one another. 
For example, a complete wiring diagram does not by itself reveal the computation executed, and a behavioural characterisation does not pinpoint the algorithm behind the observations. 

The learning level is unusually tractable for machines, whose entire developmental trajectory can be recorded.  
\citet{hamrick2020levelsanalysismachinelearning} suggested implementing levels of analysis for machine learning models. 
They noted that critiques of a model's capabilities, when scoped to a specific level, would allow one to determine which component of the model a given critique targets. 
\citet{mccoylevelsofanalysis} also proposed levels of analysis, but for LLMs. 
Their framework focuses on the mechanics of LLMs (e.g., behaviour as a consequence of the training objective); we extend it to analyses that rely on interpreting models' natural-language output. 

Cognitive science learnt, at some cost, to keep these levels apart and to state which level a claim addresses \citep{krakauer2017neuroscience}. 
This practice is less established in AI research. 
For example, benchmark scores (a behavioural observation) are stated as evidence of `reasoning', a claim about process under a rarely-defined term \citep{huang-chang-2023-towards}. 
A model's verbal account of its own reasoning is sometimes taken at face value. 
Their self-explanations, however, can be unfaithful to the computation that produced the output \citep{turpin2023unfaithful,lindsey2025biology}, or logically inconsistent \citep{zhao-etal-2026-chain}.
\footnote{Taking a machine's output at face value predates LLMs---ELIZA \citep{eliza,elizafooled} is a prime example of this. 
It is also present in humans: human introspective reports are known to be unreliable \citep{nisbett1977telling}, and additional testing is needed to draw reliable conclusions.} 
Behavioural experiments should not be confined to the computational level: 
well-designed manipulations, error analyses and transfer tests constrain the algorithmic level too; 
analogous to reaction-time and error data in human cognitive psychology.

\section{Machine Cognition: Definition and Scope}\label{sec:scope}

\subsection{What counts as a subject of machine cognition?}

A purely information-processing definition (`the study of how machines store, process and apply information') is too broad, since everything a computer does is information processing.\footnote{It also falls prey to common criticisms of computationalism and/or cognitive science, such as the fact that `information' or `processing' are not well defined, if at all (see, e.g., \citealt{platocomputationalism}).} 
A definition in terms of `intelligence' would use a term that is contested in all three branches of cognitive science \citep{chollet2019measure,hernandezorallo2017measure}. 
Instead, we propose an \emph{explanatory-gap} criterion.
To state it without committing to a particular kind of machine, we distinguish three notions.
A machine's \emph{specification} is everything set before or outside the process by which it acquires its capacities.
Its \emph{development} is that process, and its \emph{acquired state} is what development produces.
For contemporary neural networks, these correspond respectively to the architecture, code, objective, data, and training procedure; to training (including post-training); and to the learnt weights.
We use neural-network terms in our examples because such systems are the most prominent machine cognisers today, but the criterion does not depend on them:

\begin{quote}
A \textbf{machine} is a system whose processes run on an engineered computational substrate.
A machine is a \textbf{subject of \mc{}} to the extent that its behaviour-relevant capacities are acquired through development rather than set by its specification, so that knowing its specification does not suffice to explain or predict some or all of its behaviour.
\end{quote}

On this criterion, a SQL database, a thermostat, and a tic-tac-toe program using minimax are out of scope: their behaviour is fully explained by their specification.

Learnt systems such as contemporary LLMs, vision-language models, and deep reinforcement learning agents are in scope. 
Their 
specification is, in principle, fully known, yet \textit{their capacities must be discovered empirically}. 
This is not necessarily a binary criterion: 
a system can be more or less in scope depending on how much of its behaviour its specification leaves unexplained. 
It is also substrate-neutral beyond requiring it to be of a computational nature. 
It does not presuppose artificiality in any deeper sense, and it leaves hybrid cases (e.g., biocomputing systems) to be argued on their merits.

Systems outside or at the low end of the scope remain useful as baselines and controls: 
A database lookup or an $n$-gram model is the machine analogue of the `simpler explanation' that Morgan's canon asks non-human animal cognition to rule out \citep{morganscanon}: 
if such a system reproduces a behaviour, that behaviour alone is not evidence of a richer cognitive process.

\subsection{Relation to human and non-human animal cognition}
\label{sec:relation}

\begin{table}[t]
\centering
\footnotesize
\begin{tabularx}{\linewidth}{@{}l X X X X@{}}
\toprule
 & \textbf{Human} & \textbf{Non-human animal} & \textbf{Machine} & \textbf{Example: LLM} \\
\midrule
Origin of capacities & Evolution, development, culture & Evolution, development (some culture) & Specification and development$^{\dagger}$ & Architecture, objective, data, post-training \\
Developmental history & Single, continuous & Single, continuous & Can be fully recorded; can be rerun & Recorded checkpoints, can be rerun \\
Embodiment & Organismic & Organismic & Typically absent or simulated; varies & Absent \\
Individuation & One body, one life & One body, one life & Copyable, parallel, resettable; unclear unit$^{\dagger}$ & Copyable, parallel, resettable, unclear unit (weights, instance, persona)  \\
Relation to human data & Producer & Largely independent & Largely based on it & Trained on it \\
Access to internals & Indirect, costly (imaging, lesions rare) & Invasive methods possible, limited & Read/write access (mostly) & Read/write access (mostly) \\
Self-report & Available, imperfect & Absent & Available; faithfulness might be unknown & Available; faithfulness unknown \\
Experimental constraints & Ethical, practical & Ethical, practical & Few existing ethical constraints;$^{\dagger}$ cost; versioning & Few existing ethical constraints;$^{\dagger}$ cost; versioning \\
Main inferential risk & Introspective illusion & Anthropomorphism / anthropodenial & Same as the other two, plus unclear provenance & Same as the other two, plus contamination, shortcuts \\
\bottomrule
\end{tabularx}
\caption{Comparison of the three branches of cognitive science, with LLMs as an example, in terms of distinguishing factors only and as they stand today. 
Many differences are graded, and several are open questions. 
We mark with $^{\dagger}$ those that we believe define the field (\secref{open}). 
In the above, machine cognition is skewed towards existing systems running on a classical computational substrate. 
We leave the door open for further divergence, or convergence, of some factors.
}\label{tab:comparison}
\end{table}

\MC{} is \emph{complementary} to human and animal cognition, not independent of them. 
Because LLMs learn from human-generated data, they inherit---or appear to inherit---some of the structure of human thought. 
They have been used productively as models of human language processing \citep{schrimpf2021language,goldstein2022shared,caucheteux2022brains} and, increasingly, of human behaviour more broadly \citep{binz2025centaur,argyle2023outofone}. 
A claim that machine cognition is (entirely) independent of human cognition would be at odds with this evidence. 
Integrative benchmarking platforms such as Brain-Score \citep{schrimpf2020brainscore,brainscore}, which score models against both neural and behavioural data, give an answer to how similar the two are. 
That answer is neither identity nor complete distinctness, but a graded, benchmark-dependent correspondence.
\MC{} takes this graded picture as its starting point. 
However, human cognition accounts for only part of the variance in machine behaviour: 
the unexplained remainder plausibly reflects mechanisms arising from LLM architecture, training objective and scale \citep{mccoy2024embers}. 
This residual is what motivates a dedicated research programme. 
Thus, existing cognitive science is the baseline---and a strong prior---for machine cognition, but does not by itself account for its subjects. 
The relationship also runs in both directions: the convergence between humans and machines informs theories of human cognition. 
Where they diverge, it shows which human-like behaviours can arise without human-like mechanisms or biology (e.g., \citealt{schijndel2021single}). 

\subsection{What machine cognition studies}
\label{sec:whatstudied}

Within the scope defined above, the \textit{central question} of \mc{} asks 
\begin{quote}
    Which processes, if any, drive a machine's observed interactions with its environment, at which level of analysis, and how confident can we be? 
    How, and to what extent, do these processes overlap with those of biological cognisers?
\end{quote}

This can be decomposed into various areas of study:

\begin{enumerate}[leftmargin=*,nosep]
  \item \textbf{Existence and characterisation.} 
  Which cognitive processes, if any, drive a machine's interaction with its environment? 
  At which level of analysis are they best described?
  \item \textbf{Origins.} 
  How do these processes arise from its specification, and how do they change across its development (the learning level, \secref{marr})?%
  \item \textbf{Conditions of application.} When and how robustly are these processes deployed, and when do they fail?
  \item \textbf{Machines as models.} Under what conditions can machines serve as models of biological cognition, or of collective phenomena (e.g. simulated populations or agent societies \citep{park2023generative})? 
  What are the validity limits of such use? Additionally, how can valid models of biological cognition be distinguished from those reflecting machine-specific phenomena? 
  \item \textbf{Machines and other cognisers.} Which processes, structures, and behaviours appear---and when---when machines interact with other cognisers, both in isolate and as a society? 
  \item \textbf{Societies of machines.} What are the resulting structures and dynamics of a system comprised of machines interacting with one another? Are there specific conditions (e.g., population size, machine type) inducing certain characteristics of the system over others?
\end{enumerate}

Out of scope are studies that treat machines purely as \emph{tools or objects} rather than as cognitive subjects. 
Examples include applied systems engineering, privacy-preserving ML, and learning algorithms evaluated solely by task performance. 
These could supply methods or findings that \mc{} uses, so the scope is about focus, not value.

\subsection{Methods across levels}
\label{sec:methods}

Analogous to the other two branches of cognitive science, \mc{} is not solely a behavioural enterprise. 
For example, methods such as lesion studies, neuroimaging and computational modelling are central to the study of biological cognition. 
Machines offer unusually powerful analogues within some of their known capabilities and features. 
Building on \citet{mccoylevelsofanalysis} and following \citet{hagendorff2023machinepsych}, who treat the methods used as complementary, we group methods by the level of analysis they most directly constrain:
\begin{itemize}[leftmargin=*,nosep]
  \item \textbf{Behavioural experiments} (computational and algorithmic levels): controlled paradigms, counterfactual variants, error analyses.
  \item \textbf{Self-report} (algorithmic level, weakly): verbalised rules or explanations, treated as data to be validated rather than as ground truth \citep{turpin2023unfaithful,pmlr-v235-chen24bl,atanasova-etal-2023-faithfulness}.
  \item \textbf{Mechanistic interpretability} (algorithmic and implementational levels): circuits, features, causal interventions \citep{olah2020zoom,lindsey2025biology}.
  \item \textbf{Neuro-AI alignment} (cross-system, representational level): comparisons of model and brain representations \citep{schrimpf2020brainscore,alkhamissi2025llmlang}.
  \item \textbf{Developmental and inferential dynamics} (learning level): analyses across stages of development (e.g., training checkpoints), across instances and/or other cognisers, and under controlled interventions on development \citep{biderman2023pythia}.
\end{itemize}

\subsection{Machine cognition, consciousness, and intelligence}\label{sec:consciousness}

Discussions of machine minds frequently conflate cognition, intelligence and consciousness \citep{anilseth}. 
We use \emph{cognition} for the processes by which the subjects identified in \secref{scope} acquire, transform, and use information to guide their interaction with their environment.
Whether a system has such processes is in principle independent of whether it has experiential states, 
and of whether its behaviour merits the label `intelligent' as per a given definition. 
\textbf{Machine cognition can and should proceed without resolving either question first}, much as non-human animal cognition research proceeded long before (and largely independently of) consensus on non-human animal consciousness. 
These questions are not excluded, however: 
we list them among the open problems (\secref{open}) and point to existing work on indicator-based assessment \citep{butlin2023consciousness,chalmers2023could}. %

\section{Principles}\label{sec:principles}

We propose the following principles, inspired by---or restating---those of \citet{mitchell2025neurips}, \citet{frank2023babysteps} and \citet{ivanova2025evaluate}. 

\paragraph{P1. State the level of analysis.} 
Every claim should identify the level it addresses (computational, algorithmic, implementational, or learning) and the evidence connecting the observation to that level. 
A claim may be elevated from one level to another (e.g. from `solves the benchmark' to `reasons by analogy') only with evidence that warrants it.

\paragraph{P2. Minimise assumptions in measurement.} 
Do not assume that a paradigm valid for humans or non-human animals is valid for machines \citep{lohn2024machinepsych,ivanova2025evaluate}. 
Establish construct validity for the population being tested: 
an instrument that returns human-like profiles for systems known to lack the construct is not measuring it \citep{lin_measurementphantoms,dewynterageofempires2}. 
Equally, do not assume the absence of a capacity because the mechanism is unfamiliar \citep{dewaal1999anthropodenial}.

\paragraph{P3. Be adversarial toward your own hypotheses.} 
Design controls for alternative strategies that could produce the observed behaviour: 
contamination, approximate retrieval, shortcuts, surface cues \citep{pfungst1911clever,geirhos2020shortcut,mitchell2025neurips}. 
As the infant social-evaluation debate shows \citep{hamlin2007social,scarf2012social,lucca2025manybabies}, iterative, adversarial replication is how such questions get settled.

\paragraph{P4. Test robustness with novel variations.} 
Use counterfactual and out-of-distribution variants that preserve the construct while changing its representation or surface form \citep{lewis2025analogy,mccoy2024embers}.

\paragraph{P5. Characterise distributions, not isolated responses.} 
Machine outputs can be stochastic and sensitive to their input, substrate, and/or version. 
Report behaviour as distributions over samples, inputs and seeds, and specify versions and run-time budgets. 
This distinguishes anecdotes from findings.

\paragraph{P6. Distinguish performance from competence.} 
Failures may reflect auxiliary task demands rather than missing capabilities \citep{hu2024auxiliary,drozdz-heilbron-2026-entity} or other factors. 
Successes may reflect the right answer for the wrong reason \citep{turpin2023unfaithful,atanasova-etal-2023-faithfulness}.

\paragraph{P7. Analyse failures and publish negative results.} 
Error patterns are often the most diagnostic data \citep{mccoy2024embers}. 
`Killjoy' results are scientific results \citep{mitchell2025neurips}.

\paragraph{P8. Leverage a machine's unique characteristics.} 
Machines can be copied, ablated, reset, ensembled, and observed across their developmental history. 
This permits within-subject manipulations and causal interventions that are impossible or unethical for biological cognisers.\footnote{It remains an open problem the extent to which this is feasible, however (\secref{open}; OP7).} 
Hypotheses should, where possible, be tested against internal evidence, and vice versa.

\paragraph{P9. Treat self-report as data, not testimony.} 
A model's account of its reasoning is a behaviour to be explained. 
Its faithfulness to the underlying computation must be established, not assumed \citep{turpin2023unfaithful,lindsey2025biology}. Self-report may also reflect role-play learnt from human text \citep{shanahan2023roleplay}.

\paragraph{P10. State definitions and assumptions.}
A conclusion without careful scoping is prone to misinterpretation.
Stating an experiment's definitions and assumptions clearly bounds the reach of its findings, and can help reconcile disparate results about a machine's capabilities.
Prefer operationalised terms; where no agreed definition exists, state the operationalisation used.

\paragraph{P11. Morgan's canon, for machines.} As adapted by \citep{dewynterageofempires2}: `in no case is a machine's activity to be interpreted in terms of higher cognitive processes, if it can be fairly interpreted in terms of processes which stand lower in the scale of cognitive evolution and development.' 

\section{Open Problems}\label{sec:open}

We list problems that we believe define the field, stated so that progress on them is, when possible, empirically assessable. 
This is a non-exhaustive list, and we expect it to progress and expand (or close) as this branch advances. 
Several of these originate in existing open problems for contemporary AI. 
We have attempted to generalise them as much as possible.

\paragraph{OP1. Prior versus search.} How much of a machine's capabilities comes from an acquired or pre-existing prior, and how much from its computational capabilities (e.g., brute force) alone? 
A machine that---say---solves a problem in one attempt, and another that solves it after 10,000 attempts, both `have the capability' in a weak sense, but differ cognitively \citep{brown2024monkeys,chollet2019measure}.\footnote{For certain systems, such as LLMs, there is evidence that reinforcement-learning post-training sharpens sampling toward solutions already reachable by the base model rather than adding new ones \citep{yue2025rl}. 
Humans also search, under tighter constraints and with accumulated culture, so the question---for contemporary AI at least---is one of characterising the trade-off, not of drawing a line between `brute force' and `real' cognition.}

\paragraph{OP2. Generalisation from finite experience.} How do certain systems generalise beyond their developmental experience (e.g., training data), and how does this compare with biological generalisation? Relatedly, what is the relationship between generalisation and creativity in artificial systems, and which processes, if any, do they share?

\paragraph{OP3. Heuristics as cognition.} When a system succeeds via superficial cues (e.g., a Clever Hans effect), the cue-reading itself may be a sophisticated process.
Characterising such heuristics, as opposed to only debunking them, could provide insight into how specific systems interact with their environment.

\paragraph{OP4. Transferability.} Answering the central question of \mc{} requires knowing to what extent cognitive tests and results for biological cognisers transfer to machines, and vice versa, including whether their developmental trajectories correspond.
Evidence from brain alignment \citep{schrimpf2021language,brainscore} and from language acquisition \citep{evanson2023acquisition,chang2022wordacq} suggests that, as with OP1, the answer is not binary, and that it likely varies by domain and system.

\paragraph{OP5. Individuation.} What is the subject of \mc{}: the acquired state (e.g., weights), a running instance, a population of samples, a prompted persona (in LLMs; \citealt{shanahan2023roleplay}), or an ensemble of systems \citep[see also][]{whereisthtemind}? 
Biological cognitive science could take the organism for granted; machine cognition cannot. 
Further, in multi-agent systems, 
is the relevant cognitive unit the individual, as per above, or the interacting population as a whole? 

\paragraph{OP6. Limits of self-improvement.} 
What are the limits of self-improvement in machine cognisers? 
In other words, to what extent can a machine determine its own, or another machine's, developmental trajectory?

\paragraph{OP7. Impact of the substrate.} Current machines exist within a classical substrate. 
Is the specific substrate (e.g., neuromorphic, analogue, quantum) responsible for the presence (or lack thereof) of certain cognitive capabilities?

\paragraph{OP8. Experience, intelligence and relevance.} Can experiential states in a machine be defined and, if so, detected? Can `intelligence' be defined in a way that applies across all three branches \citep{chollet2019measure,hernandezorallo2017measure}? And to what extent do these questions matter for the scientific, practical, and ethical treatment of such systems? 
Finally, echoing Smale's eighteenth problem \citep{smale1998problems}: what are the limits of intelligence, artificial and human?

\section{Alternative Views}
\label{sec:alternatives}

Additional views can be found in \appref{extraviews}. 

\paragraph{AV1: Existing cognitive science is sufficient.} 
Cognitive science is broad enough to include machines, and this is precisely our proposal. 
The conceptual tools that matter most (construct validity, controls, levels of analysis) transfer well. 
What does not transfer automatically are specific paradigms, tools, and the assumptions built into them about embodiment, development, and single-subject identity (\tabref{comparison}). 
Growing the field to cover machines requires adapting these explicitly. 
A new branch---not a new discipline---is necessary, similar to how non-human animal cognition adapts its own assumptions and principles from human cognition.

\paragraph{AV2: Developmental divergence between humans and machines is assumed, not shown.}
We agree that this is an open question, and we treat it as one (\secref{open}, OP4).
Existing evidence is mixed: some studies find that language models pass through acquisition stages resembling children's \citep{evanson2023acquisition}, while others find marked differences \citep{chang2022wordacq}.
Our argument does not depend on the answer.
It depends only on the observation that human cognition leaves a residual in machine behaviour, which holds whether or not developmental trajectories correspond.

\paragraph{AV3: Mechanistic interpretability already answers these questions.} 
Interpretability operates mainly at the algorithmic and implementational levels of neural networks. 
Its explanations are most informative when the behaviour being explained has been well characterised, which is where behavioural standards help. 
As with any young field, many findings are specific to particular models and tasks, and establishing their generality is an active direction within interpretability itself \citep{olah2020zoom}. 
Interpretability needs \mc{}'s behavioural standards just as \mc{} needs interpretability's tools for generalisable statements; 
much as neuroscience's own mechanistic analyses need behaviour \citep{krakauer2017neuroscience}.

\paragraph{AV4: Without embodiment there is no cognition.} 
Proponents of embodied and enactive cognition \citep{newen2018oxford,varelathompsonrosch1991,Chemero2009-CHEREC-2} may reject the premise. 
Our explanatory-gap criterion does not presuppose that machines have cognition in a strong sense; 
it asks whether they have processes requiring empirical investigation. 
Whether the answer counts as `cognition' under 4E criteria\footnote{Embodied, Embedded, Extended, and Enactive.} is itself a question the field can inform, for instance by comparing embodied and disembodied systems.

\paragraph{AV5: Cognitive vocabulary anthropomorphises machines.} (see also AV10, \appref{extraviews}) 
Certain views hold that describing machines in terms of beliefs, reasoning, or understanding is anthropomorphic projection onto systems that are simply modelling the statistics of their training data \citep{bender2021parrots,shanahan2024talking}. 
Loose attribution is a concern, which we address with P1--P3, P10 and P11. 
However, confirming whether a given cognitive description applies to a specific machine is an empirical question. 
Declaring it false in advance is as much an assumption as declaring it true \citep{dewaal1999anthropodenial,morganscanon,dewynterageofempires2}. 
\MC{} uses cognitive terms as hypotheses about process, to be tested against simpler alternatives. %
Taking such alternatives seriously is the best way to adjudicate between views, not a concession to either. 
Moreover, empirical and theoretical remarks require well-defined, measurable terms (P10). 
Claims on attributes without such definitions cannot be scientifically confirmed, and hence cannot be placed at any of the levels from \secref{marr}. Finally, the use of cognitive vocabulary is widely established in the study of non-human animal cognition --- which also provides us with principles for carefully avoiding anthropomorphisation.

\paragraph{AV6: This has been proposed before.} 
In part, it has (\secref{precursors}), and we build directly on that work. 
Our contribution is not the claim that machine behaviour deserves study, but a proposal to consolidate existing behavioural, mechanistic, neuro-AI, and learning-level approaches, and the principles proposed for each, within cognitive science, under shared levels of analysis and an explicit scope. 
Cognitive science itself began this way: its component disciplines predated it, and its contribution was to bring them together \citep{thagard2005mind}.

\section{Call to Action}\label{sec:cta}

\begin{enumerate}[leftmargin=*,nosep]
  \item \textbf{Authors} should state the level of analysis of each claim. Claims beyond that level must present evidence warranting the elevation (P1), based on clearly stated scope and terminology (P10). 
  \item \textbf{Reviewers and venues} should treat replications, robustness studies and negative results as contributions rather than as `incremental', and should ask for controls for alternative explanations (P3, P7). 
  Mirroring the authors, reviewers should seek explicit statements as to which level the results correspond to (P1, P10). 
  \item \textbf{Experimenters} should report behaviour as distributions, with versions, inputs and run-time budgets (P5), and should validate instruments transferred from research on biological cognisers (P2).
  \item \textbf{The community} should build shared venues, platforms (e.g.,  \citealt{brainscore}), datasets, and training that explicitly deal with \mc{}, bringing together ML, psychology, neuroscience, linguistics and philosophy. 
  Cognitive science programmes should teach machine cognition alongside human and animal cognition; ML programmes should teach experimental design and construct validity.
\end{enumerate}

\section{Conclusion}\label{sec:conclusion}

Machine cognisers now operate with enough autonomy and at enough scale that understanding their behaviour has become both a scientific and a practical necessity. 
Their capabilities, together with their unusual characteristics, raise two questions: 
\textit{which processes, if any, drive their behaviour, and how do these overlap with those of biological cognisers?} 
Research on these questions is currently fragmented across disciplines, methods, and venues, and as a consequence it often yields contradictory results. 
Addressing them cohesively requires establishing \mc{} as a branch of cognitive science, complementary to human and non-human animal cognition. 
Bringing existing efforts under shared levels of analysis and principles, and building a community around them, would make results easier to interpret, compare, and build upon. 

To this end, we proposed a scope defined by an \textit{explanatory gap}: 
a machine is a subject of \mc{} to the extent that its specification does not explain its behaviour (\secref{scope}). 
This avoids dependence on contested notions such as intelligence or consciousness. 
We grounded the field's methods in Marr's levels of analysis, extended with Poggio's learning level, and argued that every claim should state the level it addresses (\secref{marr}). 
Drawing on cognitive science, we then proposed principles for assumption-minimal measurement (\secref{principles}), 
outlined open problems that define the field's agenda (\secref{open}), 
and called for concrete changes in how claims about machine cognition are reported and reviewed (\secref{cta}).

Cognitive science has expanded before: from adults to infants, and from humans to other animals. 
Each expansion required reworking existing methods and principles, and adding new ones when necessary. 
Each taught the field, sometimes the hard way, to guard against both anthropomorphism and anthropodenial. 
Machines call for a further expansion, because they combine properties that no previously studied cogniser has. 
They exhibit capacities once thought specific to biological organisms, but can be copied, reset, ablated, and inspected in ways no organism can, and respond to their environment in ways current methods do not anticipate. 
They are also replaced quickly, so findings about a specific model may be outdated within months---and hence such learnings might not age or hold well.
The field must therefore \textit{study general relations}, 
rather than catalogue individual models. 
As it matures, its research focus should \textit{move from debunking individual claims to characterising the processes behind them}. %

Establishing a dedicated branch does not mean that \mc{} should stand apart. 
The lessons, tools, and principles of biological cognition are its starting point, and it should progressively adapt them to its own needs. 
The benefits also run in both directions: 
the convergence of machines with biological cognisers offers models with unprecedented experimental access. 
The divergence reveals which behaviours can arise without human-like mechanisms. 
Both maintain a symbiotic exchange of explanations about their own cognisers. 
Realising these benefits in a lasting manner requires the shared standards, venues, and training outlined in \secref{cta}, and a community to sustain them. 
Expanding cognitive science once more is, we believe, the most reliable way to understand the systems we are building and, in the process, to learn more about their biological counterparts.

\section*{Acknowledgements}
The authors wish to thank Martin Schrimpf and Catherine Finegan-Dollak for their valuable feedback on this work.

\section*{Disclosure}
Claude Opus 5.5 was used for assistance on drafting and grammar checking of this document. 
The authors reviewed the content and claims.

\DeclareRobustCommand{\DE}[3]{#2}
\DeclareRobustCommand{\VAN}[3]{#2}
\printbibliography

@inproceedings{
hu2024auxiliary,
title={Auxiliary task demands mask the capabilities of smaller language models},
author={Jennifer Hu and Michael Frank},
booktitle={First Conference on Language Modeling},
year={2024},
url={https://openreview.net/forum?id=U5BUzSn4tD}
}

@book{newen2018oxford,
    author = {},
    editor = {Newen, Albert and De Bruin, Leon and Gallagher, Shaun},
    title = {The Oxford Handbook of 4E Cognition},
    publisher = {Oxford University Press},
    year = {2018},
    month = {09},
    isbn = {9780198735410},
    doi = {10.1093/oxfordhb/9780198735410.001.0001},
    url = {https://doi.org/10.1093/oxfordhb/9780198735410.001.0001},
}

@inproceedings{bender2021parrots,
     author = {Bender, Emily M. and Gebru, Timnit and McMillan-Major, Angelina and Shmitchell, Shmargaret},
     title = {On the Dangers of Stochastic Parrots: Can Language Models Be Too Big?},
     booktitle = {FAccT '21: Proceedings of the 2021 ACM Conference on Fairness, Accountability, and Transparency},
     pages = {610--623},
     year = {2021},
     doi={10.1145/3442188.3445922}
   }

@inproceedings{raji2021benchmark,
 author = {Raji, Deborah and Denton, Emily and Bender, Emily M. and Hanna, Alex and Paullada, Amandalynne},
 booktitle = {Proceedings of the Neural Information Processing Systems Track on Datasets and Benchmarks},
 editor = {J. Vanschoren and S. Yeung},
 pages = {},
 title = {AI and the Everything in the Whole Wide World Benchmark},
 url = {https://datasets-benchmarks-proceedings.neurips.cc/paper_files/paper/2021/file/084b6fbb10729ed4da8c3d3f5a3ae7c9-Paper-round2.pdf},
 volume = {1},
 year = {2021}
}

@article{geirhos2020shortcut,
  author = {Geirhos, Robert and Jacobsen, J{\"o}rn-Henrik and Michaelis, Claudio and Zemel, Richard and Brendel, Wieland and Bethge, Matthias and Wichmann, Felix A.},
  title = {Shortcut learning in deep neural networks},
  journal = {Nature Machine Intelligence},
  volume = {2},
  pages = {665--673},
  year = {2020},
  doi={10.1038/s42256-020-00257-z}
}

@article{mccoy2024embers,
author = {R. Thomas McCoy  and Shunyu Yao  and Dan Friedman  and Mathew D. Hardy  and Thomas L. Griffiths },
title = {Embers of autoregression show how large language models are shaped by the problem they are trained to solve},
journal = {Proceedings of the National Academy of Sciences},
volume = {121},
number = {41},
pages = {e2322420121},
year = {2024},
doi = {10.1073/pnas.2322420121},
URL = {https://www.pnas.org/doi/abs/10.1073/pnas.2322420121},
eprint = {https://www.pnas.org/doi/pdf/10.1073/pnas.2322420121}}

@article{lin_measurementphantoms,
    author = {Zhicheng Lin },
    title = {A validity-guided workflow for robust large language model research in psychology},
    journal = {Behavior Research Methods},
    year = {2026},
    volume=58,
    number=216,
    doi={10.3758/s13428-026-03073-2}
}

@inproceedings{lohn2024machinepsych,
    title = "Is Machine Psychology here? On Requirements for Using Human Psychological Tests on Large Language Models",
    author = {L{\"o}hn, Lea  and
      Kiehne, Niklas  and
      Ljapunov, Alexander  and
      Balke, Wolf-Tilo},
    editor = "Mahamood, Saad  and
      Minh, Nguyen Le  and
      Ippolito, Daphne",
    booktitle = "Proceedings of the 17th International Natural Language Generation Conference",
    month = sep,
    year = "2024",
    address = "Tokyo, Japan",
    publisher = "Association for Computational Linguistics",
    url = "https://aclanthology.org/2024.inlg-main.19/",
    doi = "10.18653/v1/2024.inlg-main.19",
    pages = "230--242"
}

@article{
lewis2025analogy,
title={Evaluating the Robustness of Analogical Reasoning in Large Language Models},
author={Martha Lewis and Melanie Mitchell},
journal={Transactions on Machine Learning Research},
issn={2835-8856},
year={2025},
url={https://openreview.net/forum?id=t5cy5v9wph},
note={}
}

@inproceedings{
li2024chain,
title={Chain of Thought Empowers Transformers to Solve Inherently Serial Problems},
author={Zhiyuan Li and Hong Liu and Denny Zhou and Tengyu Ma},
booktitle={The Twelfth International Conference on Learning Representations},
year={2024},
url={https://openreview.net/forum?id=3EWTEy9MTM}
}

@article{schijndel2021single,
author = {Marten {\VAN{Schijndel}{van}{Van} Schijndel} and Linzel Tal},
title = {Single-Stage Prediction Models Do Not Explain the Magnitude of Syntactic Disambiguation Difficulty},
journal = {Cognitive Science},
volume = {45},
number = {6},
pages = {e12988},
doi = {https://doi.org/10.1111/cogs.12988},
url = {https://onlinelibrary.wiley.com/doi/abs/10.1111/cogs.12988},
eprint = {https://onlinelibrary.wiley.com/doi/pdf/10.1111/cogs.12988},
year = {2021}
}

@article{bowers2023deep, title={Deep problems with neural network models of human vision}, volume={46}, DOI={10.1017/S0140525X22002813}, journal={Behavioral and Brain Sciences}, author={Bowers, Jeffrey S. and Malhotra, Gaurav and Dujmović, Marin and Llera Montero, Milton and Tsvetkov, Christian and Biscione, Valerio and Puebla, Guillermo and Adolfi, Federico and Hummel, John E. and Heaton, Rachel F. and et al.}, year={2023}, pages={e385}}

@Article{Mahowald2024,
author={Mahowald, Kyle
and Ivanova, Anna A.
and Blank, Idan A.
and Kanwisher, Nancy
and Tenenbaum, Joshua B.
and Fedorenko, Evelina},
title={Dissociating language and thought in large language models},
journal={Trends in Cognitive Sciences},
year={2024},
month={6},
day={01},
publisher={Elsevier},
volume={28},
number={6},
pages={517-540},
issn={1364-6613},
doi={10.1016/j.tics.2024.01.011},
url={https://doi.org/10.1016/j.tics.2024.01.011}
}

@InProceedings{pmlr-v70-ritter17a,
  title = 	 {Cognitive Psychology for Deep Neural Networks: A Shape Bias Case Study},
  author =       {Samuel Ritter and David G. T. Barrett and Adam Santoro and Matt M. Botvinick},
  booktitle = 	 {Proceedings of the 34th International Conference on Machine Learning},
  pages = 	 {2940--2949},
  year = 	 {2017},
  editor = 	 {Precup, Doina and Teh, Yee Whye},
  volume = 	 {70},
  series = 	 {Proceedings of Machine Learning Research},
  month = 	 {8},
  publisher =    {PMLR},
  url = 	 {https://proceedings.mlr.press/v70/ritter17a.html}
}

@Article{Bonnefon2020,
author={Bonnefon, Jean-Fran{\c{c}}ois
and Rahwan, Iyad},
title={Machine Thinking, Fast and Slow},
journal={Trends in Cognitive Sciences},
year={2020},
month={12},
day={01},
publisher={Elsevier},
volume={24},
number={12},
pages={1019-1027},
issn={1364-6613},
doi={10.1016/j.tics.2020.09.007},
url={https://doi.org/10.1016/j.tics.2020.09.007}
}

@article{tennie2009ratcheting,
  author = {Tennie, Claudio and Call, Josep and Tomasello, Michael},
  title = {Ratcheting up the ratchet: on the evolution of cumulative culture},
  journal = {Philosophical Transactions of the Royal Society of London. Series B, Biological Sciences},
  shortjournal = {Philos Trans R Soc Lond B Biol Sci},
  year = {2009},
  month = aug,
  volume = {364},
  number = {1528},
  pages = {2405--2415},
  doi = {10.1098/rstb.2009.0052},
  pmid = {19620111},
  issn = {1471-2970},
}

@article{riedl2012no,
  author = {Riedl, Katrin and Jensen, Keith and Call, Josep and Tomasello, Michael},
  title = {No third-party punishment in chimpanzees},
  journal = {Proceedings of the National Academy of Sciences of the United States of America},
  shortjournal = {Proc Natl Acad Sci U S A},
  year = {2012},
  month = sep,
  volume = {109},
  number = {37},
  pages = {14824--14829},
  doi = {10.1073/pnas.1203179109},
  pmid = {22927412},
  issn = {1091-6490},
}

@article{osc2015,
  author = {{Open Science Collaboration}},
  title = {Estimating the reproducibility of psychological science},
  journal = {Science},
  volume = {349},
  number = {6251},
  pages = {aac4716},
  year = {2015},
  doi={10.1126/science.aac4716}
}

@article{merrill2023,
    author = {Merrill, William and Sabharwal, Ashish},
    title = {The Parallelism Tradeoff: Limitations of Log-Precision Transformers},
    journal = {Transactions of the Association for Computational Linguistics},
    volume = {11},
    pages = {531-545},
    year = {2023},
    month = {06},
    issn = {2307-387X},
    doi = {10.1162/tacl_a_00562},
    url = {https://doi.org/10.1162/tacl_a_00562},
    eprint = {https://direct.mit.edu/tacl/article-pdf/doi/10.1162/tacl_a_00562/2131191/tacl_a_00562.pdf},
}

@article{
wei2022emergent,
title={Emergent Abilities of Large Language Models},
author={Jason Wei and Yi Tay and Rishi Bommasani and Colin Raffel and Barret Zoph and Sebastian Borgeaud and Dani Yogatama and Maarten Bosma and Denny Zhou and Donald Metzler and Ed H. Chi and Tatsunori Hashimoto and Oriol Vinyals and Percy Liang and Jeff Dean and William Fedus},
journal={Transactions on Machine Learning Research},
issn={2835-8856},
year={2022},
url={https://openreview.net/forum?id=yzkSU5zdwD},
note={Survey Certification}
}

@inproceedings{NEURIPS2018_5a4be1fa,
 author = {Jacot, Arthur and Gabriel, Franck and Hongler, Clement},
 booktitle = {Advances in Neural Information Processing Systems},
 editor = {S. Bengio and H. Wallach and H. Larochelle and K. Grauman and N. Cesa-Bianchi and R. Garnett},
 pages = {},
 publisher = {Curran Associates, Inc.},
 title = {Neural Tangent Kernel: Convergence and Generalization in Neural Networks},
 url = {https://proceedings.neurips.cc/paper_files/paper/2018/file/5a4be1fa34e62bb8a6ec6b91d2462f5a-Paper.pdf},
 volume = {31},
 year = {2018}
}

@inproceedings{schaeffer2023mirage,
 author = {Schaeffer, Rylan and Miranda, Brando and Koyejo, Sanmi},
 booktitle = {Advances in Neural Information Processing Systems},
 doi = {10.52202/075280-2425},
 editor = {A. Oh and T. Naumann and A. Globerson and K. Saenko and M. Hardt and S. Levine},
 pages = {55565--55581},
 publisher = {Curran Associates, Inc.},
 title = {Are Emergent Abilities of Large Language Models a Mirage?},
 url = {https://proceedings.neurips.cc/paper_files/paper/2023/file/adc98a266f45005c403b8311ca7e8bd7-Paper-Conference.pdf},
 volume = {36},
 year = {2023}
}

@misc{ullman2023tom,
      title={Large Language Models Fail on Trivial Alterations to Theory-of-Mind Tasks}, 
      author={Tomer Ullman},
      year={2023},
      eprint={2302.08399},
      archivePrefix={arXiv},
      primaryClass={cs.AI},
      url={https://arxiv.org/abs/2302.08399}, 
}

@article{strachan2024tom,
  author = {James W. A. Strachan and Dalila Albergo and Giulia Borghini and Oriana Pansardi and Eugenio Scaliti and Saurabh Gupta and Krati Saxena and Alessandro Rufo and Stefano Panzeri and Guido Manzi and Michael S. A. Graziano and Cristina Becchio},
  title = {Testing theory of mind in large language models and humans},
  journal = {Nature Human Behaviour},
  volume = {8},
  pages = {1285--1295},
  year = {2024},
  doi={10.1038/s41562-024-01882-z}
}

@article{webb2023analogical,
  author = {Webb, Taylor and Holyoak, Keith J. and Lu, Hongjing},
  title = {Emergent analogical reasoning in large language models},
  journal = {Nature Human Behaviour},
  volume = {7},
  pages = {1526--1541},
  year = {2023},
  doi={10.1038/s41562-023-01659-w}
}

@inproceedings{turpin2023unfaithful,
 author = {Turpin, Miles and Michael, Julian and Perez, Ethan and Bowman, Samuel},
 booktitle = {Advances in Neural Information Processing Systems},
 doi = {10.52202/075280-3275},
 editor = {A. Oh and T. Naumann and A. Globerson and K. Saenko and M. Hardt and S. Levine},
 pages = {74952--74965},
 publisher = {Curran Associates, Inc.},
 title = {Language Models Don\textquotesingle t Always Say What They Think: Unfaithful Explanations in Chain-of-Thought Prompting},
 url = {https://proceedings.neurips.cc/paper_files/paper/2023/file/ed3fea9033a80fea1376299fa7863f4a-Paper-Conference.pdf},
 volume = {36},
 year = {2023}
}

@misc{hamrick2020levelsanalysismachinelearning,
      title={Levels of Analysis for Machine Learning}, 
      author={Jessica Hamrick and Shakir Mohamed},
      year={2020},
      eprint={2004.05107},
      archivePrefix={arXiv},
      primaryClass={cs.CY},
      url={https://arxiv.org/abs/2004.05107}, 
      note={Published as a workshop paper at Bridging AI and Cognitive Science (ICLR 2020)}
}

@article{mccoylevelsofanalysis,
    author = {Ku, Alexander and Campbell, Declan and Bai, Xuechunzi and Geng, Jiayi and Liu, Ryan and Marjieh, Raja and McCoy, R. Thomas and Nam, Andrew and Sucholutsky, Ilia and Zhang, Liyi and Zhu, Jian-Qiao and Griffiths, Thomas},
    title = {Levels of analysis for large language models},
    journal = {Philosophical Transactions of the Royal Society A: Mathematical, Physical and Engineering Sciences},
    volume = {384},
    number = {2320},
    pages = {20250012},
    year = {2026},
    month = {05},
    issn = {1364-503X},
    doi = {10.1098/rsta.2025.0012},
    url = {https://doi.org/10.1098/rsta.2025.0012},
    eprint = {https://royalsocietypublishing.org/rsta/article-pdf/doi/10.1098/rsta.2025.0012/6137865/rsta.2025.0012.pdf},
}

@article{shanahan2023roleplay,
  author = {Shanahan, Murray and McDonell, Kyle and Reynolds, Laria},
  title = {Role play with large language models},
  journal = {Nature},
  volume = {623},
  pages = {493--498},
  year = {2023},
  doi={10.1038/s41586-023-06647-8}
}

@article{kosinski2024tom,
author = {Michal Kosinski },
title = {Evaluating large language models in theory of mind tasks},
journal = {Proceedings of the National Academy of Sciences},
volume = {121},
number = {45},
pages = {e2405460121},
year = {2024},
doi = {10.1073/pnas.2405460121},
URL = {https://www.pnas.org/doi/abs/10.1073/pnas.2405460121},
eprint = {https://www.pnas.org/doi/pdf/10.1073/pnas.2405460121}}

@article{poggio2012levels,
author = {Tomaso Poggio},
title ={The Levels of Understanding Framework, Revised},
journal = {Perception},
volume = {41},
number = {9},
pages = {1017-1023},
year = {2012},
doi = {10.1068/p7299},
    note ={PMID: 23409366},
URL = { https://doi.org/10.1068/p7299},
eprint = { https://doi.org/10.1068/p7299}
}

@InProceedings{biderman2023pythia,
  title = 	 {Pythia: A Suite for Analyzing Large Language Models Across Training and Scaling},
  author =       {Biderman, Stella and Schoelkopf, Hailey and Anthony, Quentin Gregory and Bradley, Herbie and O'Brien, Kyle and Hallahan, Eric and Khan, Mohammad Aflah and Purohit, Shivanshu and Prashanth, Usvsn Sai and Raff, Edward and Skowron, Aviya and Sutawika, Lintang and Van Der Wal, Oskar},
  booktitle = 	 {Proceedings of the 40th International Conference on Machine Learning},
  pages = 	 {2397--2430},
  year = 	 {2023},
  editor = 	 {Krause, Andreas and Brunskill, Emma and Cho, Kyunghyun and Engelhardt, Barbara and Sabato, Sivan and Scarlett, Jonathan},
  volume = 	 {202},
  series = 	 {Proceedings of Machine Learning Research},
  month = 	 {7},
  publisher =    {PMLR},
  url = 	 {https://proceedings.mlr.press/v202/biderman23a.html}
}

@article{nisbett1977telling,
	author = {Richard E. Nisbett and Timothy D. Wilson},
	doi = {10.1037/0033-295x.84.3.231},
	journal = {Psychological Review},
	number = {3},
	pages = {231--59},
	title = {Telling More Than We Can Know: Verbal Reports on Mental Processes},
	volume = {84},
	year = {1977}
}

@article{argyle2023outofone, title={Out of One, Many: Using Language Models to Simulate Human Samples}, volume={31}, DOI={10.1017/pan.2023.2}, number={3}, journal={Political Analysis}, author={Argyle, Lisa P. and Busby, Ethan C. and Fulda, Nancy and Gubler, Joshua R. and Rytting, Christopher and Wingate, David}, year={2023}, pages={337–351}}

@inproceedings{park2023generative,
    author    = {Park, Joon Sung and O'Brien, Joseph C. and Cai, Carrie J.
                and Morris, Meredith Ringel and Liang, Percy and Bernstein, Michael S.},
    title     = {Generative Agents: Interactive Simulacra of Human Behavior},
    booktitle = {Proceedings of the 36th Annual ACM Symposium on User Interface
                Software and Technology (UIST)},
    year      = {2023},
    pages     = {1--22},
    doi       = {10.1145/3586183.3606763}
}

@article{goldstein2022shared,
  author = {Marcel Binz and Elif Akata and Matthias Bethge and Franziska Brändle and Fred Callaway and Julian Coda-Forno and Peter Dayan and Can Demircan and Maria K. Eckstein and Noémi Éltető and Thomas L. Griffiths and Susanne Haridi and Akshay K. Jagadish and Li Ji-An and Alexander Kipnis and Sreejan Kumar and Tobias Ludwig and Marvin Mathony and Marcelo Mattar and Alireza Modirshanechi and Surabhi S. Nath and Joshua C. Peterson and Milena Rmus and Evan M. Russek and Tankred Saanum and Johannes A. Schubert and Luca M. Schulze Buschoff and Nishad Singhi and Xin Sui and Mirko Thalmann and Fabian J. Theis and Vuong Truong and Vishaal Udandarao and Konstantinos Voudouris and Robert Wilson and Kristin Witte and Shuchen Wu and Dirk U. Wulff and Huadong Xiong and Eric Schulz},
  title = {Shared computational principles for language processing in humans and deep language models},
  journal = {Nature Neuroscience},
  volume = {25},
  pages = {369--380},
  year = {2022},
  doi={10.1038/s41593-022-01026-4}
}

@article{caucheteux2022brains,
  author = {Caucheteux, Charlotte and King, Jean-R{\'e}mi},
  title = {Brains and algorithms partially converge in natural language processing},
  journal = {Communications Biology},
  volume = {5},
  pages = {134},
  year = {2022},
  doi={s42003-022-03036-1}
}

@article{binz2025centaur,
  author = {Marcel Binz and Elif Akata and Matthias Bethge and Franziska Brändle and Fred Callaway and Julian Coda-Forno and Peter Dayan and Can Demircan and Maria K. Eckstein and Noémi Éltető and Thomas L. Griffiths and Susanne Haridi and Akshay K. Jagadish and Li Ji-An and Alexander Kipnis and Sreejan Kumar and Tobias Ludwig and Marvin Mathony and Marcelo Mattar and Alireza Modirshanechi and Surabhi S. Nath and Joshua C. Peterson and Milena Rmus and Evan M. Russek and Tankred Saanum and Johannes A. Schubert and Luca M. Schulze Buschoff and Nishad Singhi and Xin Sui and Mirko Thalmann and Fabian J. Theis and Vuong Truong and Vishaal Udandarao and Konstantinos Voudouris and Robert Wilson and Kristin Witte and Shuchen Wu and Dirk U. Wulff and Huadong Xiong and Eric Schulz},
  title = {A foundation model to predict and capture human cognition},
  journal = {Nature},
  year = {2025},
  doi = {10.1038/s41586-025-09215-4},
  volume = {644},
  pages={1002-1009}
}

@inproceedings{alkhamissi2025llmlang,
    title = "The {LLM} Language Network: A Neuroscientific Approach for Identifying Causally Task-Relevant Units",
    author = "AlKhamissi, Badr  and
      Tuckute, Greta  and
      Bosselut, Antoine  and
      Schrimpf, Martin",
    editor = "Chiruzzo, Luis  and
      Ritter, Alan  and
      Wang, Lu",
    booktitle = "Proceedings of the 2025 Conference of the Nations of the {A}mericas Chapter of the {A}ssociation for {C}omputational {L}inguistics: Human Language Technologies (Volume 1: Long Papers)",
    month = apr,
    year = "2025",
    address = "Albuquerque, New Mexico",
    publisher = "Association for Computational Linguistics",
    url = "https://aclanthology.org/2025.naacl-long.544/",
    doi = "10.18653/v1/2025.naacl-long.544",
    pages = "10887--10911",
    ISBN = "979-8-89176-189-6"
}

@article{shiffrin2023probing,
  author = {Shiffrin, Richard and Mitchell, Melanie},
  title = {Probing the psychology of {AI} models},
  journal = {Proceedings of the National Academy of Sciences},
  volume = {120},
  number = {10},
  pages = {e2300963120},
  year = {2023},
  doi={10.1073/pnas.2300963120}
}

@book{thagard2005mind,
  author = {Thagard, Paul},
  title = {Mind: Introduction to Cognitive Science},
  edition = {2nd},
  publisher = {MIT Press},
  year = {2005}
}

@inproceedings{
rane2025transitive,
title={Position: Principles of Animal Cognition to Improve {LLM} Evaluations},
author={Sunayana Rane and Cyrus F. Kirkman and Graham Todd and Amanda Royka and Ryan M.C. Law and Erica Cartmill and Jacob Gates Foster},
booktitle={Forty-second International Conference on Machine Learning Position Paper Track},
year={2025},
url={https://openreview.net/forum?id=gCPJFcHskT}
}

@article{voudouris2025comparative,
    author = {Konstantinos Voudouris and Lucy Cheke and Eric Schulz},
    title = {Bringing comparative cognition approaches to {AI} systems},
    journal = {Nature Reviews Psychology},
    pages={363--364},
    volume=4,
    year = 2025,
    doi = {10.1038/s44159-025-00456-8}
}

@book{hernandezorallo2017measure,
  author = {Hern{\'a}ndez-Orallo, Jos{\'e}},
  title = {The Measure of All Minds: Evaluating Natural and Artificial Intelligence},
  publisher = {Cambridge University Press},
  year = {2017}
}

@incollection{sloman1984space,
  author = {Sloman, Aaron},
  title = {The Structure of the Space of Possible Minds},
  booktitle = {The Mind and the Machine: Philosophical Aspects of Artificial Intelligence},
  editor = {Torrance, Steve},
  publisher = {Ellis Horwood},
  year = {1984},
  doi={10.1017/9781316594179}
}

@article{frank2023babysteps,
  author = {Frank, Michael C.},
  title = {Baby steps in evaluating the capacities of large language models},
  journal = {Nature Reviews Psychology},
  volume = {2},
  pages = {451--452},
  year = {2023},
  doi = {10.1038/s44159-023-00211-x}
}

@article{TOMASELLO2003153,
title = {Chimpanzees understand psychological states – the question is which ones and to what extent},
journal = {Trends in Cognitive Sciences},
volume = {7},
number = {4},
pages = {153-156},
year = {2003},
issn = {1364-6613},
doi = {https://doi.org/10.1016/S1364-6613(03)00035-4},
url = {https://www.sciencedirect.com/science/article/pii/S1364661303000354},
author = {Michael Tomasello and Josep Call and Brian Hare}
}

@book{pfungst1911clever,
  author = {Pfungst, Oskar},
  title = {Clever Hans (The Horse of Mr. Von Osten): A Contribution to Experimental Animal and Human Psychology},
  publisher = {Henry Holt},
  year = {1911}
}

@article{CALL2008187,
title = {Does the chimpanzee have a theory of mind? 30 years later},
journal = {Trends in Cognitive Sciences},
volume = {12},
number = {5},
pages = {187-192},
year = {2008},
issn = {1364-6613},
doi = {https://doi.org/10.1016/j.tics.2008.02.010},
url = {https://www.sciencedirect.com/science/article/pii/S1364661308000892},
author = {Josep Call and Michael Tomasello}
}

@article{scarf2012social,
  author = {Scarf, Damian and Imuta, Kana and Colombo, Michael and Hayne, Harlene},
  title = {Social Evaluation or Simple Association? Simple Associations May Explain Moral Reasoning in Infants},
  journal = {PLoS ONE},
  volume = {7},
  number = {8},
  doi = {10.1371/journal.pone.0042698},
  pages = {e42698},
  year = {2012}
}

@article{lucca2025manybabies,
  author = {Kelsey Lucca and Francis Yuen and Yiyi Wang and Nicolás Alessandroni and Olivia Allison and Mario Alvarez and Emma L. Axelsson and Janina Baumer and Heidi A. Baumgartner and Julie Bertels and Mitali Bhavsar and Krista Byers-Heinlein and Arthur Capelier-Mourguy and Hitomi Chijiiwa and Chantelle S.-S. Chin and Natalie Christner and Laura K. Cirelli and John Corbit and Moritz M. Daum and Tiffany Doan and Michaela Dresel and Anna Exner and Wenxi Fei and Samuel H. Forbes and Laura Franchin and Michael C. Frank and Alessandra Geraci and Michelle Giraud and Megan E. Gornik and Charlotte Grosse Wiesmann and Tobias Grossmann and Isabelle M. Hadley and Naomi Havron and Annette M. E. Henderson and Emmy Higgs Matzner and Bailey A. Immel and Grzegorz Jankiewicz and Wiktoria Jędryczka and Yasuhiro Kanakogi and Jonathan F. Kominsky and Casey Lew-Williams and Zoe Liberman and Liquan Liu and Yilin Liu and Miriam T. Loeffler and Alia Martin and Julien Mayor and Xianwei Meng and Michal Misiak and David Moreau and Mira L. Nencheva and Linda S. Oña and Yenny Otálora and Markus Paulus and Bill Pepe and Charisse B. Pickron and Lindsey J. Powell and Marina Proft and Alyssa A. Quinn and Hannes Rakoczy and Peter J. Reschke and Ronit Roth-Hanania and Katrin Rothmaler and Karola Schlegelmilch and Laura Schlingloff-Nemecz and Mark A. Schmuckler and Tobias Schuwerk and Sabine Seehagen and Hilal H. Şen and Munna R. Shainy and Valentina Silvestri and Melanie Soderstrom and Jessica Sommerville and Hyun-joo Song and Piotr Sorokowski and Sandro E. Stutz and Yanjie Su and Hernando Taborda-Osorio and Alvin W. M. Tan and Denis Tatone and Teresa Taylor-Partridge and Chiu Kin Adrian Tsang and Arkadiusz Urbanek and Florina Uzefovsky and Ingmar Visser and Annie E. Wertz and Madison Williams and Kristina Wolsey and Terry Tin-Yau Wong and Amanda M. Woodward and Yang Wu and Zhen Zeng and Lucie Zimmer and J. Kiley Hamlin},
  title = {Infants' social evaluation of helpers and hinderers: A large-scale, multi-lab, coordinated replication study},
  journal = {Developmental Science},
  year = {2024},
  doi={10.1111/desc.13581},
  volume=28,
  issue=1,
}

@misc{chollet2019measure,
      title={On the Measure of Intelligence}, 
      author={François Chollet},
      year={2019},
      eprint={1911.01547},
      archivePrefix={arXiv},
      primaryClass={cs.AI},
      url={https://arxiv.org/abs/1911.01547}, 
}

@inproceedings{yue2025rl,
 author = {Yue, Yang and Chen, Zhiqi and Lu, Rui and Zhao, Andrew and Wang, Zhaokai and Yue, Yang and Song, Shiji and Huang, Gao},
 booktitle = {Advances in Neural Information Processing Systems},
 doi = {10.52202/085713-1933},
 editor = {D. Belgrave and C. Zhang and H. Lin and R. Pascanu and P. Koniusz and M. Ghassemi and N. Chen},
 pages = {57654--57689},
 publisher = {Curran Associates, Inc.},
 title = {Does Reinforcement Learning Really Incentivize Reasoning Capacity in LLMs Beyond the Base Model?},
 url = {https://proceedings.neurips.cc/paper_files/paper/2025/file/537d5aa768c2d534016a4d06f87bc8fb-Paper-Conference.pdf},
 volume = {38, Main Conference},
 year = {2025}
}

@article{smale1998problems,
  author = {Smale, Steve},
  title = {Mathematical problems for the next century},
  journal = {The Mathematical Intelligencer},
  volume = {20},
  number = {2},
  pages = {7--15},
  year = {1998},
  doi = {10.1007/BF03025291}
}

@misc{butlin2023consciousness,
      title={Consciousness in Artificial Intelligence: Insights from the Science of Consciousness}, 
      author={Patrick Butlin and Robert Long and Eric Elmoznino and Yoshua Bengio and Jonathan Birch and Axel Constant and George Deane and Stephen M. Fleming and Chris Frith and Xu Ji and Ryota Kanai and Colin Klein and Grace Lindsay and Matthias Michel and Liad Mudrik and Megan A. K. Peters and Eric Schwitzgebel and Jonathan Simon and Rufin VanRullen},
      year={2023},
      eprint={2308.08708},
      archivePrefix={arXiv},
      primaryClass={cs.AI},
      url={https://arxiv.org/abs/2308.08708}, 
}

@misc{brown2024monkeys,
      title={Large Language Monkeys: Scaling Inference Compute with Repeated Sampling}, 
      author={Bradley Brown and Jordan Juravsky and Ryan Ehrlich and Ronald Clark and Quoc V. Le and Christopher Ré and Azalia Mirhoseini},
      year={2024},
      eprint={2407.21787},
      archivePrefix={arXiv},
      primaryClass={cs.LG},
      url={https://arxiv.org/abs/2407.21787}, 
}

@inproceedings{evanson2023acquisition,
    title = "Language acquisition: do children and language models follow similar learning stages?",
    author = "Evanson, Linnea  and
      Lakretz, Yair  and
      King, Jean R{\'e}mi",
    editor = "Rogers, Anna  and
      Boyd-Graber, Jordan  and
      Okazaki, Naoaki",
    booktitle = "Findings of the {A}ssociation for {C}omputational {L}inguistics: {ACL} 2023",
    month = jul,
    year = "2023",
    address = "Toronto, Canada",
    publisher = "Association for Computational Linguistics",
    url = "https://aclanthology.org/2023.findings-acl.773/",
    doi = "10.18653/v1/2023.findings-acl.773",
    pages = "12205--12218"
}

@article{chang2022wordacq,
    title = "Word Acquisition in Neural Language Models",
    author = "Chang, Tyler A.  and
      Bergen, Benjamin K.",
    editor = "Roark, Brian  and
      Nenkova, Ani",
    journal = "Transactions of the Association for Computational Linguistics",
    volume = "10",
    year = "2022",
    address = "Cambridge, MA",
    publisher = "MIT Press",
    url = "https://aclanthology.org/2022.tacl-1.1/",
    doi = "10.1162/tacl_a_00444",
    pages = "1--16"
}

@article{hamlin2007social,
  author = {Hamlin, J. Kiley and Wynn, Karen and Bloom, Paul},
  title = {Social evaluation by preverbal infants},
  journal = {Nature},
  volume = {450},
  pages = {557--559},
  year = {2007},
  doi = {10.1038/nature06288}
}

@article{hare2000chimpanzees,
title = {Chimpanzees know what conspecifics do and do not see},
journal = {Animal Behaviour},
volume = {59},
number = {4},
pages = {771-785},
year = {2000},
issn = {0003-3472},
doi = {https://doi.org/10.1006/anbe.1999.1377},
url = {https://www.sciencedirect.com/science/article/pii/S0003347299913775},
author = {Brian Hare and Josep Call and Bryan Agnetta and Michael Tomasello}
}

@article{Searle1980, title={Minds, brains, and programs}, volume={3}, DOI={10.1017/S0140525X00005756}, number={3}, journal={Behavioral and Brain Sciences}, author={Searle, John R.}, year={1980}, pages={417–424}}

@article{turing,
    author = {Alan Turing},
    title = {I.—COMPUTING MACHINERY AND INTELLIGENCE},
    journal = {Mind},
    volume = {LIX},
    number = {236},
    pages = {433-460},
    year = {1950},
    month = {10},
    issn = {0026-4423},
    doi = {10.1093/mind/LIX.236.433},
    url = {https://doi.org/10.1093/mind/LIX.236.433},
    eprint = {https://academic.oup.com/mind/article-pdf/LIX/236/433/61209000/mind_lix_236_433.pdf},
}

@inproceedings{huang-chang-2023-towards,
    title = "Towards Reasoning in Large Language Models: A Survey",
    author = "Huang, Jie  and
      Chang, Kevin Chen-Chuan",
    editor = "Rogers, Anna  and
      Boyd-Graber, Jordan  and
      Okazaki, Naoaki",
    booktitle = "Findings of the Association for Computational Linguistics: ACL 2023",
    month = jul,
    year = "2023",
    address = "Toronto, Canada",
    publisher = "Association for Computational Linguistics",
    url = "https://aclanthology.org/2023.findings-acl.67",
    doi = "10.18653/v1/2023.findings-acl.67",
    pages = "1049--1065",
}

@misc{stanfordhai,
title ={The 2026 {AI} Index Report},
author={{Stanford Institute for Human-Centered Artificial Intelligence (HAI)}},
date={2026},
url={https://hai.stanford.edu/ai-index/2026-ai-index-report/technical-performance}
}

@incollection{morganscanon,
    author={C. Lloyd Morgan},
    year={1903},
    booktitle={An Introduction to Comparative Psychology},
    publisher={W. Scott},
    title={Chapter 3. {O}ther minds than ours},
}

@online{hfopenai,
    author = {Hugo Larcher and Adrien Carreira and raphael g and Christophe Rannou},
    title={Anatomy of a Frontier Lab Agent Intrusion: A Technical Timeline of the {J}uly 2026 Incident },
    year=2026,
    url={https://huggingface.co/blog/agent-intrusion-technical-timeline}
}

@online{openaihf,
    title = {The Hugging Face incident and the road ahead},
    author = {{OpenAI}},
    url = {https://openai.com/index/hugging-face-incident-and-the-road-ahead/},
    year = 2026
}

@article{krakauer2017neuroscience,
  author = {Krakauer, John W. and Ghazanfar, Asif A. and Gomez-Marin, Alex and MacIver, Malcolm A. and Poeppel, David},
  title = {Neuroscience Needs Behavior: Correcting a Reductionist Bias},
  journal = {Neuron},
  volume = {93},
  number = {3},
  pages = {480--490},
  year = {2017}
}

@misc{anilseth,
title={Three reasons why {AI} is not conscious and perhaps never will be},
author={Anil K. Seth and Ned Block and Giulio Tononi},
year={2026},
date={2026},
url={https://www.nature.com/articles/d41586-026-03313-7}
}

@techreport{gans2026artificial,
  author      = {Gans, Joshua S.},
  title       = {Artificial Jagged Intelligence: When {AI} Benchmarks Misstate Deployment Value},
  institution = {National Bureau of Economic Research},
  type        = {Working Paper},
  number      = {34712},
  year        = {2026},
  month       = {6},
  doi         = {10.3386/w34712},
}

@article{dellacqua2023jagged,
  author = {Dell'Acqua, Fabrizio and McFowland III, Edward and Mollick, Ethan R. and Hila Lifshitz and Katherine C. Kellogg and Saran Rajendran and Lisa Krayer and François Candelon and Karim R. Lakhani},
  title = {Navigating the Jagged Technological Frontier: Field Experimental Evidence of the Effects of {AI} on Knowledge Worker Productivity and Quality},
  journal = {Organization Science},
  volume=37,
  issue=2,
  pages={403--423},
  doi={10.1287/orsc.2025.21838},
  year=2026
}

@inproceedings{atanasova-etal-2023-faithfulness,
    title = "Faithfulness Tests for Natural Language Explanations",
    author = "Atanasova, Pepa  and
      Camburu, Oana-Maria  and
      Lioma, Christina  and
      Lukasiewicz, Thomas  and
      Simonsen, Jakob Grue  and
      Augenstein, Isabelle",
    editor = "Rogers, Anna  and
      Boyd-Graber, Jordan  and
      Okazaki, Naoaki",
    booktitle = "Proceedings of the 61st Annual Meeting of the {A}ssociation for {C}omputational {L}inguistics (Volume 2: Short Papers)",
    month = jul,
    year = "2023",
    address = "Toronto, Canada",
    publisher = "Association for Computational Linguistics",
    url = "https://aclanthology.org/2023.acl-short.25/",
    doi = "10.18653/v1/2023.acl-short.25",
    pages = "283--294"
}

@InProceedings{pmlr-v235-chen24bl,
  title = 	 {Do Models Explain Themselves? {C}ounterfactual Simulatability of Natural Language Explanations},
  author =       {Chen, Yanda and Zhong, Ruiqi and Ri, Narutatsu and Zhao, Chen and He, He and Steinhardt, Jacob and Yu, Zhou and Mckeown, Kathleen},
  booktitle = 	 {Proceedings of the 41st International Conference on Machine Learning},
  pages = 	 {7880--7904},
  year = 	 {2024},
  editor = 	 {Salakhutdinov, Ruslan and Kolter, Zico and Heller, Katherine and Weller, Adrian and Oliver, Nuria and Scarlett, Jonathan and Berkenkamp, Felix},
  volume = 	 {235},
  series = 	 {Proceedings of Machine Learning Research},
  month = 	 {7},
  publisher =    {PMLR},
  url = 	 {https://proceedings.mlr.press/v235/chen24bl.html}
}

@inproceedings{zhou-etal-2026-vision,
    title = "Where Do Vision-Language Models Fail on Abstract Reasoning? An Information Processing Analysis of {ARC}",
    author = "Zhou, Xuan  and
      Wei, Xuefeng  and
      Qu, Zhi  and
      Sakai, Yusuke  and
      Kamigaito, Hidetaka  and
      Watanabe, Taro",
    editor = "Lee, Hung-Yi  and
      Dev, Sunipa  and
      Li, Junyi Jessy  and
      Elliott, Desmond",
    booktitle = "Proceedings of the 2026 Conference on Empirical Methods in Natural Language Processing",
    month = oct,
    year = "2026",
    address = "Budapest, Hungary",
    publisher = "Association for Computational Linguistics",
    url = "https://aclanthology.org/2026.emnlp-main.2595/",
    doi = "10.18653/2026.emnlp-main.2595",
    pages = "58927--58947",
    ISBN = "979-8-89176-459-0"
}

@article{
xu2024llms,
title={{LLM}s and the Abstraction and Reasoning Corpus: Successes, Failures, and the Importance of Object-based Representations},
author={Yudong Xu and Wenhao Li and Pashootan Vaezipoor and Scott Sanner and Elias Boutros Khalil},
journal={Transactions on Machine Learning Research},
issn={2835-8856},
year={2024},
url={https://openreview.net/forum?id=E8m8oySvPJ},
note={}
}

@misc{yang2026createcreativityevaluationvlms,
      title={{CREATE}: Creativity Evaluation of {VLMs} using the Visual Remote Associates Test}, 
      author={Ziqing Yang and Anubhav Jangra and Smaranda Muresan},
      year={2026},
      eprint={2610.18569},
      archivePrefix={arXiv},
      primaryClass={cs.CL},
      url={https://arxiv.org/abs/2610.18569}, 
}

@misc{openai2025sycophancy,
  author = {OpenAI},
  title = {Sycophancy in {GPT-4o}: What happened and what we're doing about it},
  year = {2025},
  howpublished = {Blog post, April 2025},
  url = {https://openai.com/index/sycophancy-in-gpt-4o/}
}

@book{dawson,
    author = {Michael R. Dawson},
    title = {(Understanding Cognitive Science},
    publisher = {John Wiley \& Sons},
    year = {1998}
}

@misc{cogscisociety,
    author={{Cognitive Science Society}},
    title={About},
    year={2026},
    howpublished={online},
    url={https://cognitivesciencesociety.org/about/}
}

@article{ricogeneralisation,
author = {Juliane Kaminski  and Josep Call  and Julia Fischer },
title = {Word Learning in a Domestic Dog: Evidence for `Fast Mapping'},
journal = {Science},
volume = {304},
number = {5677},
pages = {1682-1683},
year = {2004},
doi = {10.1126/science.1097859},
URL = {https://www.science.org/doi/abs/10.1126/science.1097859},
eprint = {https://www.science.org/doi/pdf/10.1126/science.1097859}}

@article{olah2020zoom,
  author = {Olah, Chris and Cammarata, Nick and Schubert, Ludwig and Goh, Gabriel and Petrov, Michael and Carter, Shan},
  title = {Zoom In: An Introduction to Circuits},
  journal = {Distill},
  year = {2020},
  doi = {10.23915/distill.00024.001}
}

@article{whereisthtemind,
    author = {Pierre Beckmann and Patrick Butlin},
    title = {Where is the Mind? {P}ersona Vectors and {LLM} Individuation},
    journal = {Ergo},
    note={Forthcoming}
}

@inproceedings{drozdz-heilbron-2026-entity,
    title = "Entity tracking emerges in sub-billion parameter language models and exceeds human performance in naturalistic narratives",
    author = "Dro{\.z}d{\.z}, Karolina  and
      Heilbron, Micha",
    editor = "Lee, Hung-Yi  and
      Dev, Sunipa  and
      Li, Junyi Jessy  and
      Elliott, Desmond",
    booktitle = "Proceedings of the 2026 Conference on Empirical Methods in Natural Language Processing",
    month = oct,
    year = "2026",
    address = "Budapest, Hungary",
    publisher = "Association for Computational Linguistics",
    url = "https://aclanthology.org/2026.emnlp-main.2231/",
    doi = "10.18653/2026.emnlp-main.2231",
    pages = "50787--50800",
    ISBN = "979-8-89176-459-0"
}

@misc{nlaunsupervised,
title={Natural Language Autoencoders Produce Unsupervised Explanations of {LLM} Activations},
author=
{Kit Fraser-Taliente and Subhash Kantamneni and Euan Ong and Dan Mossing and Christina Lu and Paul C. Bogdan and Emmanuel Ameisen and James Chen and Dzmitry Kishylau and Adam Pearce and Julius Tarng and Alex Wu and Jeff Wu and Yang Zhang and Daniel M. Ziegler and Evan Hubinger and Joshua Batson and Jack Lindsey and Samuel Zimmerman and Samuel Marks},
url={https://transformer-circuits.pub/2026/nla/index.html},
year={2026}
}

@misc{lindsey2025biology,
  author = { Jack Lindsey and Wes Gurnee and Emmanuel Ameisen and Brian Chen and Adam Pearce and Nicholas L. Turner and Craig Citro and 
David Abrahams and Shan Carter and Basil Hosmer et al.},
  title = {On the Biology of a Large Language Model},
  url={https://transformer-circuits.pub/2025/attribution-graphs/biology.html},
  year = {2025}
}

@misc{brainscore,
    author={{Brain-Score}},
    title={Brain-Score},
    url={https://www.brain-score.org/},
    year={2026}
}

@misc{evalevals,
    author={ {EvalEval Coalition }},
    title={ EvalEval Coalition },
    url={evalevalai.com},
    year={2026}
}

@inproceedings{GPT3,
    author = {Brown, Tom B. and Mann, Benjamin and Ryder, Nick and Subbiah, Melanie and Kaplan, Jared and Dhariwal, Prafulla and Neelakantan, Arvind and Shyam, Pranav and Sastry, Girish and Askell, Amanda and Agarwal, Sandhini and Herbert-Voss, Ariel and Krueger, Gretchen and Henighan, Tom and Child, Rewon and Ramesh, Aditya and Ziegler, Daniel M. and Wu, Jeffrey and Winter, Clemens and Hesse, Christopher and Chen, Mark and Sigler, Eric and Litwin, Mateusz and Gray, Scott and Chess, Benjamin and Clark, Jack and Berner, Christopher and McCandlish, Sam and Radford, Alec and Sutskever, Ilya and Amodei, Dario},
    title = {Language Models Are Few-Shot Learners},
    year = {2020},
    isbn = {9781713829546},
    publisher = {Curran Associates Inc.},
    address = {Red Hook, NY, USA},
    booktitle = {Proceedings of the 34th International Conference on Neural Information Processing Systems},
    articleno = {159},
    numpages = {25},
    location = {Vancouver, BC, Canada},
    series = {NeurIPS'20}
}

@inproceedings{ansari-etal-2026-reasoning,
    title = "Reasoning Well, Judging Poorly: Theory of Mind Scaffolding Exposes the Limits of {LLM} Persuasion Judges",
    author = "Ansari, Baktash  and
      Dewan, Mouly  and
      Mashhadi, Afra",
    editor = "Lee, Hung-Yi  and
      Dev, Sunipa  and
      Li, Jessy  and
      Elliott, Desmond",
    booktitle = "Findings of the {A}ssociation for {C}omputational {L}inguistics: {EMNLP} 2026",
    month = oct,
    year = "2026",
    address = "Budapest, Hungary",
    publisher = "Association for Computational Linguistics",
    url = "https://aclanthology.org/2026.findings-emnlp.529/",
    doi = "10.18653/2026.findings-emnlp.529",
    pages = "11088--11109",
    ISBN = "979-8-89176-462-0"
}

@article{
liang2023helm,
title={Holistic Evaluation of Language Models},
author={Percy Liang and Rishi Bommasani and Tony Lee and Dimitris Tsipras and Dilara Soylu and Michihiro Yasunaga and Yian Zhang and Deepak Narayanan and Yuhuai Wu and Ananya Kumar and Benjamin Newman and Binhang Yuan and Bobby Yan and Ce Zhang and Christian Alexander Cosgrove and Christopher D Manning and Christopher Re and Diana Acosta-Navas and Drew Arad Hudson and Eric Zelikman and Esin Durmus and Faisal Ladhak and Frieda Rong and Hongyu Ren and Huaxiu Yao and Jue WANG and Keshav Santhanam and Laurel Orr and Lucia Zheng and Mert Yuksekgonul and Mirac Suzgun and Nathan Kim and Neel Guha and Niladri S. Chatterji and Omar Khattab and Peter Henderson and Qian Huang and Ryan Andrew Chi and Sang Michael Xie and Shibani Santurkar and Surya Ganguli and Tatsunori Hashimoto and Thomas Icard and Tianyi Zhang and Vishrav Chaudhary and William Wang and Xuechen Li and Yifan Mai and Yuhui Zhang and Yuta Koreeda},
journal={Transactions on Machine Learning Research},
issn={2835-8856},
year={2023},
url={https://openreview.net/forum?id=iO4LZibEqW},
note={Featured Certification, Expert Certification}
}

@book{narayanan2024snakeoil,
  author = {Narayanan, Arvind and Kapoor, Sayash},
  title = {{AI} Snake Oil: What Artificial Intelligence Can Do, What It Can't, and How to Tell the Difference},
  publisher = {Princeton University Press},
  year = {2024}
}

@article{schrimpf2020brainscore,
title = {Integrative Benchmarking to Advance Neurally Mechanistic Models of Human Intelligence},
journal = {Neuron},
volume = {108},
number = {3},
pages = {413-423},
year = {2020},
issn = {0896-6273},
doi = {https://doi.org/10.1016/j.neuron.2020.07.040},
url = {https://www.sciencedirect.com/science/article/pii/S089662732030605X},
author = {Martin Schrimpf and Jonas Kubilius and Michael J. Lee and N. Apurva {Ratan Murty} and Robert Ajemian and James J. DiCarlo}
}

@misc{millierebuckner2024intro,
      title={A Philosophical Introduction to Language Models -- Part {I}: Continuity With Classic Debates}, 
      author={Raphaël Millière and Cameron Buckner},
      year={2024},
      eprint={2401.03910},
      archivePrefix={arXiv},
      primaryClass={cs.CL},
      url={https://arxiv.org/abs/2401.03910}, 
}

@article{mitchell2023understanding,
author = {Melanie Mitchell  and David C. Krakauer },
title = {The debate over understanding in AI’s large language models},
journal = {Proceedings of the National Academy of Sciences},
volume = {120},
number = {13},
pages = {e2215907120},
year = {2023},
doi = {10.1073/pnas.2215907120},
URL = {https://www.pnas.org/doi/abs/10.1073/pnas.2215907120},
eprint = {https://www.pnas.org/doi/pdf/10.1073/pnas.2215907120}}

@article{PILLEY2011184,
title = {Border collie comprehends object names as verbal referents},
journal = {Behavioural Processes},
volume = {86},
number = {2},
pages = {184-195},
year = {2011},
issn = {0376-6357},
doi = {https://doi.org/10.1016/j.beproc.2010.11.007},
url = {https://www.sciencedirect.com/science/article/pii/S0376635710002925},
author = {John W. Pilley and Alliston K. Reid}
}

@book{animalcognition,
    author = {Clive D. L. Wynne and Monique A. R. Udell},
    title = {Animal Cognition: Evolution, Behavior and Cognition},
    publisher = {Red Globe Press},
    year = {2020}
}

@article{burnell2023reporting,
author = {Ryan Burnell  and Wout Schellaert  and John Burden  and Tomer D. Ullman  and Fernando Martinez-Plumed  and Joshua B. Tenenbaum  and Danaja Rutar  and Lucy G. Cheke  and Jascha Sohl-Dickstein  and Melanie Mitchell  and Douwe Kiela  and Murray Shanahan  and Ellen M. Voorhees  and Anthony G. Cohn  and Joel Z. Leibo  and Jose Hernandez-Orallo },
title = {Rethink reporting of evaluation results in {AI}},
journal = {Science},
volume = {380},
number = {6641},
pages = {136-138},
year = {2023},
doi = {10.1126/science.adf6369},
URL = {https://www.science.org/doi/abs/10.1126/science.adf6369},
eprint = {https://www.science.org/doi/pdf/10.1126/science.adf6369}}

@article{
schrimpf2021language,
author = {Martin Schrimpf  and Idan Asher Blank  and Greta Tuckute  and Carina Kauf  and Eghbal A. Hosseini  and Nancy Kanwisher  and Joshua B. Tenenbaum  and Evelina Fedorenko },
title = {The neural architecture of language: Integrative modeling converges on predictive processing},
journal = {Proceedings of the National Academy of Sciences},
volume = {118},
number = {45},
pages = {e2105646118},
year = {2021},
doi = {10.1073/pnas.2105646118},
URL = {https://www.pnas.org/doi/abs/10.1073/pnas.2105646118},
eprint = {https://www.pnas.org/doi/pdf/10.1073/pnas.2105646118}}

@article{shanahan2024talking,
  author = {Shanahan, Murray},
  title = {Talking About Large Language Models},
  journal = {Communications of the ACM},
  volume = {67},
  number = {2},
  pages = {68--79},
  year = {2024},
  doi={10.1145/3624724}
}

@article{rahwan2019machine,
    author = {Iyad Rahwan and Manuel Cebrian and Nick Obradovich and Josh Bongard and Jean-François Bonnefon and Cynthia Breazeal and Jacob W. Crandall and Nicholas A. Christakis and Iain D. Couzin and Matthew O. Jackson and Nicholas R. Jennings and Ece Kamar and Isabel M. Kloumann and Hugo Larochelle and David Lazer and Richard McElreath and Alan Mislove and David C. Parkes and Alex ‘Sandy’ Pentland and Margaret E. Roberts and Azim Shariff and Joshua B. Tenenbaum and Michael Wellman },
    title = {Machine behaviour},
    journal = {Nature},
    year = 2019,
    volume=568,
    number={477--486},
    doi={10.1038/s41586-019-1138-y}
}

@article{ivanova2025evaluate,
  author = {Ivanova, Anna A.},
  title = {How to evaluate the cognitive abilities of {LLMs}},
  journal = {Nature Human Behaviour},
  year = {2025},
  volume=9,
  pages={230--233},
}

@misc{mitchell2025neurips,
  author = {Mitchell, Melanie},
  title = {On the Science of `Alien Intelligences: Evaluating Cognitive Capabilities in Babies, Animals, and {AI}},
  year = {2025},
  howpublished = {Keynote, NeurIPS 2025; essay in \emph{{AI}: A Guide for Thinking Humans} (Substack)},
  note = {https://neurips.cc/virtual/2025/loc/san-diego/invited-talk/109607}
}

@article{
binz2023gpt3,
author = {Marcel Binz  and Eric Schulz },
title = {Using cognitive psychology to understand {GPT}-3},
journal = {Proceedings of the National Academy of Sciences},
volume = {120},
number = {6},
pages = {e2218523120},
year = {2023},
doi = {10.1073/pnas.2218523120},
URL = {https://www.pnas.org/doi/abs/10.1073/pnas.2218523120},
eprint = {https://www.pnas.org/doi/pdf/10.1073/pnas.2218523120}}

@article{hagendorff2023machinepsych,
  author = {Hagendorff, Thilo and Dasgupta, Ishita and Binz, Marcel and Chan, Stephanie C. Y. and Lampinen, Andrew and Wang, Jane X. and Akata, Zeynep and Schulz, Eric},
  title = {Machine Psychology for language models},
  journal = {Science Advances},
  volume=12,
  year = {2026},
  doi={10.1126/sciadv.aec1912}
}

@book{moravec1988mind,
  author = {Moravec, Hans},
  title = {Mind Children: The Future of Robot and Human Intelligence},
  publisher = {Harvard University Press},
  year = {1988}
}

@inproceedings{
saxena2025clocks,
title={Clock and Calendar Understanding Challenges in Multimodal Large Language Models},
author={Rohit Saxena and Aryo Pradipta Gema and Pasquale Minervini},
booktitle={Workshop on Reasoning and Planning for Large Language Models},
year={2025},
url={https://openreview.net/forum?id=5gfC2BmBw6}
}

@book{marrvision,
    author = {David Marr},
    title = {Vision: A Computational Investigation into the Human Representation and Processing of Visual Information},
    publisher = {The MIT Press},
    year = 2010,
    doi={10.7551/mitpress/9780262514620.001.0001},
    note={Originally published in 1982}
}

@misc{dewynterageofempires2,
      title={If LLMs Have Human-Like Attributes, Then So Does Age of Empires II}, 
      author={Adrian {\DE{Wynter}{de}{De} Wynter}},
      year={2026},
      eprint={2605.31514},
      archivePrefix={arXiv},
      primaryClass={cs.CL},
      url={https://arxiv.org/abs/2605.31514}, 
}

@article{dewaal1999anthropodenial,
  author = {Frans B. M. {\DE{Waal}{de}{De} Waal}},
  title = {Anthropomorphism and Anthropodenial: Consistency in Our Thinking about Humans and Other Animals},
  journal = {Philosophical Topics},
  volume = {27},
  number = {1},
  pages = {255--280},
  year = {1999}
}

@book{varelathompsonrosch1991,
author={Francisco J. Varela and Eleanor Rosch and Evan Thompson},
title={The Embodied Mind: Cognitive Science and Human Experience},
publisher={MIT Press},
year=1991
}

@book{Chemero2009-CHEREC-2,
	author = {Anthony Chemero},
	editor = {},
	publisher = {Bradford},
	title = {Radical Embodied Cognitive Science},
	year = {2009}
}

@InCollection{platocomputationalism,
	author       =	{Rescorla, Michael},
	title        =	{{The Computational Theory of Mind}},
	booktitle    =	{The {Stanford} Encyclopedia of Philosophy},
	editor       =	{Edward N. Zalta and Uri Nodelman},
	howpublished =	{\url{https://plato.stanford.edu/archives/fall2025/entries/computational-mind/}},
	year         =	{2025},
	edition      =	{{F}all 2025},
	publisher    =	{Metaphysics Research Lab, Stanford University}
}

@book{elizafooled,
title={Hello, I’m Eliza: Fünfzig Jahre Gespräche mit Computern},
author={Marianna Baranovska},
editor={Stefan Höltgen},
year=2018,
publisher={Projekt},
note={In German in the original}
}

@book{eliza,
author={Joseph Weizenbaum},
title={Computer Power and Human Reason: From Judgment to Calculation},
year={1976},
publisher={W H Freeman \& Co}
}

@inproceedings{zhao-etal-2026-chain,
    title = "Is Chain-of-Thought Reasoning of {LLM}s a Mirage? A Data Distribution Lens",
    author = "Zhao, Chengshuai  and
      Tan, Zhen  and
      Ma, Pingchuan  and
      Li, Dawei  and
      Jiang, Bohan  and
      Wang, Yancheng  and
      Yang, Yingzhen  and
      Liu, Huan",
    editor = "Liakata, Maria  and
      Moreira, Viviane P.  and
      Zhang, Jiajun  and
      Jurgens, David",
    booktitle = "Findings of the {A}ssociation for {C}omputational {L}inguistics: {ACL} 2026",
    month = jul,
    year = "2026",
    address = "San Diego, California, United States",
    publisher = "Association for Computational Linguistics",
    url = "https://aclanthology.org/2026.findings-acl.749/",
    doi = "10.18653/v1/2026.findings-acl.749",
    pages = "15231--15261",
    ISBN = "979-8-89176-395-1"
}

@article{chalmers2023could,
	author = {David J. Chalmers},
	journal = {Boston Review},
	title = {Could a Large Language Model Be Conscious?},
	volume = {1},
	year = {2023}
}

@article{berg1977physics,
  title={Physics of chemoreception},
  author={Berg, Howard C and Purcell, Edward M},
  journal={Biophysical journal},
  volume={20},
  number={2},
  pages={193--219},
  year={1977},
  publisher={Elsevier}
}

@article{sourjik2010spatial,
  title={Spatial organization in bacterial chemotaxis},
  author={Sourjik, Victor and Armitage, Judith P},
  journal={The EMBO journal},
  volume={29},
  number={16},
  pages={2724},
  year={2010}
}

@article{segall1986temporal,
  title={Temporal comparisons in bacterial chemotaxis.},
  author={Segall, Jeffrey E and Block, Steven M and Berg, Howard C},
  journal={Proceedings of the National Academy of Sciences},
  volume={83},
  number={23},
  pages={8987--8991},
  year={1986}
}

@article{nguyen2024remark,
  title={Remark on the entropy production of adaptive run-and-tumble chemotaxis},
  author={Nguyen, Minh DN and Pham, Phuc H and Ngo, Khang V and Do, Van H and Li, Shengkai and Phan, Trung V},
  journal={Physica A: Statistical Mechanics and its Applications},
  volume={634},
  pages={129452},
  year={2024},
  publisher={Elsevier}
}

@article{wheeler2024individual,
  title={Individual bacterial cells can use spatial sensing of chemical gradients to direct chemotaxis on surfaces},
  author={Wheeler, James HR and Foster, Kevin R and Durham, William M},
  journal={Nature Microbiology},
  volume={9},
  number={9},
  pages={2308--2322},
  year={2024},
  publisher={Nature Publishing Group UK, London}
}

@inproceedings{
si2025can,
title={Can {LLM}s Generate Novel Research Ideas? A Large-Scale Human Study with 100+ {NLP} Researchers},
author={Chenglei Si and Diyi Yang and Tatsunori Hashimoto},
booktitle={The Thirteenth International Conference on Learning Representations},
year={2025},
url={https://openreview.net/forum?id=M23dTGWCZy}
}

@inproceedings{
west2025base,
title={Base Models Beat Aligned Models at Randomness and Creativity},
author={Peter West and Christopher Potts},
booktitle={Second Conference on Language Modeling},
year={2025},
url={https://openreview.net/forum?id=vqN8uom4A1}
}

@article{salvi2025conversational,
  title={On the conversational persuasiveness of GPT-4},
  author={Salvi, Francesco and Horta Ribeiro, Manoel and Gallotti, Riccardo and West, Robert},
  journal={Nature Human Behaviour},
  volume={9},
  number={8},
  pages={1645--1653},
  year={2025},
  publisher={Nature Publishing Group UK, London}
}

@book{sutton2018rl,
  author = {Sutton, Richard S. and Barto, Andrew G.},
  title = {Reinforcement Learning: An Introduction},
  edition = {2nd}, publisher = {MIT Press}, year = {2018}
}

@inproceedings{ouyang2022instructgpt,
 author = {Ouyang, Long and Wu, Jeffrey and Jiang, Xu and Almeida, Diogo and Wainwright, Carroll and Mishkin, Pamela and Zhang, Chong and Agarwal, Sandhini and Slama, Katarina and Ray, Alex and Schulman, John and Hilton, Jacob and Kelton, Fraser and Miller, Luke and Simens, Maddie and Askell, Amanda and Welinder, Peter and Christiano, Paul F and Leike, Jan and Lowe, Ryan},
 booktitle = {Advances in Neural Information Processing Systems},
 doi = {10.52202/068431-2011},
 editor = {S. Koyejo and S. Mohamed and A. Agarwal and D. Belgrave and K. Cho and A. Oh},
 pages = {27730--27744},
 publisher = {Curran Associates, Inc.},
 title = {Training language models to follow instructions with human feedback},
 url = {https://proceedings.neurips.cc/paper_files/paper/2022/file/b1efde53be364a73914f58805a001731-Paper-Conference.pdf},
 volume = {35},
 year = {2022}
}

@inproceedings{szegedy2014intriguing,
  author = {Szegedy, Christian and Zaremba, Wojciech and Sutskever, Ilya and Bruna, Joan and Erhan, Dumitru and Goodfellow, Ian and Fergus, Rob},
  title = {Intriguing properties of neural networks},
  booktitle = {International Conference on Learning Representations},
  year = {2014}
}

@book{birch2024edge,
  author = {Birch, Jonathan},
  title = {The Edge of Sentience: Risk and Precaution in Humans, Other Animals, and {AI}},
  publisher = {Oxford University Press},
  year = {2024}
}

@misc{long2024welfare,
      title={Taking AI Welfare Seriously}, 
      author={Robert Long and Jeff Sebo and Patrick Butlin and Kathleen Finlinson and Kyle Fish and Jacqueline Harding and Jacob Pfau and Toni Sims and Jonathan Birch and David Chalmers},
      year={2024},
      eprint={2411.00986},
      archivePrefix={arXiv},
      primaryClass={cs.CY},
      url={https://arxiv.org/abs/2411.00986}, 
}

@inproceedings{elsayed2018adversarial,
 author = {Elsayed, Gamaleldin and Shankar, Shreya and Cheung, Brian and Papernot, Nicolas and Kurakin, Alexey and Goodfellow, Ian and Sohl-Dickstein, Jascha},
 booktitle = {Advances in Neural Information Processing Systems},
 editor = {S. Bengio and H. Wallach and H. Larochelle and K. Grauman and N. Cesa-Bianchi and R. Garnett},
 pages = {},
 publisher = {Curran Associates, Inc.},
 title = {Adversarial Examples that Fool both Computer Vision and Time-Limited Humans},
 url = {https://proceedings.neurips.cc/paper_files/paper/2018/file/8562ae5e286544710b2e7ebe9858833b-Paper.pdf},
 volume = {31},
 year = {2018}
}

@article{schultz1997reward,
author = {Wolfram Schultz  and Peter Dayan  and P. Read Montague },
title = {A Neural Substrate of Prediction and Reward},
journal = {Science},
volume = {275},
number = {5306},
pages = {1593-1599},
year = {1997},
doi = {10.1126/science.275.5306.1593},
URL = {https://www.science.org/doi/abs/10.1126/science.275.5306.1593},
eprint = {https://www.science.org/doi/pdf/10.1126/science.275.5306.1593}}

@article{hare2002domestication,
author = {Brian Hare  and Michelle Brown  and Christina Williamson  and Michael Tomasello },
title = {The Domestication of Social Cognition in Dogs},
journal = {Science},
volume = {298},
number = {5598},
pages = {1634-1636},
year = {2002},
doi = {10.1126/science.1072702},
URL = {https://www.science.org/doi/abs/10.1126/science.1072702},
eprint = {https://www.science.org/doi/pdf/10.1126/science.1072702}}

@article{kelley2014illusion,
    author = {Kelley, Laura A. and Kelley, Jennifer L.},
    title = {Animal visual illusion and confusion: the importance of a perceptual perspective},
    journal = {Behavioral Ecology},
    volume = {25},
    number = {3},
    pages = {450-463},
    year = {2014},
    month = {05},
    issn = {1045-2249},
    doi = {10.1093/beheco/art118},
    url = {https://doi.org/10.1093/beheco/art118},
    eprint = {https://academic.oup.com/beheco/article-pdf/25/3/450/1368718/art118.pdf},
}

@article{dickinson1994goal,
author={Dickinson, Anthony
and Balleine, Bernard},
title={Motivational control of goal-directed action},
journal={Animal Learning {\&} Behavior},
year={1994},
month={3},
day={01},
volume={22},
number={1},
pages={1-18},
issn={1532-5830},
doi={10.3758/BF03199951},
url={https://doi.org/10.3758/BF03199951}
}

@incollection{mccloskey1989catastrophic,
title = {Catastrophic Interference in Connectionist Networks: {The} Sequential Learning Problem},
editor = {Gordon H. Bower},
series = {Psychology of Learning and Motivation},
publisher = {Academic Press},
volume = {24},
pages = {109-165},
year = {1989},
issn = {0079-7421},
doi = {https://doi.org/10.1016/S0079-7421(08)60536-8},
url = {https://www.sciencedirect.com/science/article/pii/S0079742108605368},
author = {Michael McCloskey and Neal J. Cohen}
}

@article{french1999catastrophic,
  author = {French, RM},
  title = {Catastrophic forgetting in connectionist networks},
  journal = {Trends in Cognitive Sciences},
  shortjournal = {Trends Cogn Sci},
  year = {1999},
  month = apr,
  volume = {3},
  number = {4},
  pages = {128--135},
  doi = {10.1016/s1364-6613(99)01294-2},
  pmid = {10322466},
  issn = {1879-307X},
}

@article{sasaki2017pigeons,
  author = {Sasaki, Takao and Biro, Dora},
  title = {Cumulative culture can emerge from collective intelligence in animal groups},
  journal = {Nature Communications},
  volume = {8}, pages = {15049}, year = {2017},
  doi={10.1038/ncomms15049}
}

@article{smith2009metacognition,
title = {The study of animal metacognition},
journal = {Trends in Cognitive Sciences},
volume = {13},
number = {9},
pages = {389-396},
year = {2009},
issn = {1364-6613},
doi = {https://doi.org/10.1016/j.tics.2009.06.009},
url = {https://www.sciencedirect.com/science/article/pii/S136466130900148X},
author = {J. David Smith}
}

@article{carruthers2008metacognition,
author = {CARRUTHERS, PETER},
title = {Meta-cognition in Animals: A Skeptical Look},
journal = {Mind \& Language},
volume = {23},
number = {1},
pages = {58-89},
doi = {https://doi.org/10.1111/j.1468-0017.2007.00329.x},
url = {https://onlinelibrary.wiley.com/doi/abs/10.1111/j.1468-0017.2007.00329.x},
eprint = {https://onlinelibrary.wiley.com/doi/pdf/10.1111/j.1468-0017.2007.00329.x},
year = {2008}
}

@article{rasch2013sleep,
author = {Rasch, Bj{\"o}rn and Born, Jan},
title = {About Sleep's Role in Memory},
journal = {Physiological Reviews},
volume = {93},
number = {2},
pages = {681-766},
year = {2013},
doi = {10.1152/physrev.00032.2012},
    note ={PMID: 23589831},


URL = {https://journals.physiology.org/doi/abs/10.1152/physrev.00032.2012},
eprint = {https://journals.physiology.org/doi/pdf/10.1152/physrev.00032.2012}
}

\newpage
\DeclareRobustCommand{\DE}[3]{#2}
\DeclareRobustCommand{\VAN}[3]{#2}

\begin{appendices}
\section*{Appendix}
\section{Additional Alternative Views}\label{app:extraviews}

\paragraph{AV7: AI evaluation already does this.} 
A growing science of AI evaluation develops benchmarks, psychometric models and measurement theory for AI systems \citep{hernandezorallo2017measure,burnell2023reporting,liang2023helm,evalevals}. 
We see this work as an essential part of \mc{}, although with a different aim and interpretation: 
evaluation primarily studies \emph{what} a system can do and how well. 
\MC{} additionally asks \emph{how} and \emph{why} the system does what it does; 
and at levels of analysis that behavioural scores alone cannot reach. 
Capability measurement without process-level understanding is limited in predicting how systems will generalise beyond the evaluated conditions \citep{mitchell2025neurips}. 
Nonetheless, AI evaluation and \mc{} are not in opposition to one another: 
if anything, they can leverage each other's tools and results, just as non-human animal cognition did with its respective fields. 

\paragraph{AV8: As interpretability matures, the field's subject matter will disappear.} 
If a machine's behaviour could be fully explained from its specification, it would fall outside the scope of \mc{}.
Note, however, that the criterion concerns explanation rather than determination.
A machine's acquired state (for neural networks, its weights) fully determines its behaviour, yet knowing every weight no more explains that behaviour than knowing every synapse explains a person's.
A complete implementational account does not replace explanation at other levels \citep{marrvision}, just as advances in neuroscience have not made psychology redundant \citep{krakauer2017neuroscience}.
Should interpretability one day render a class of machines fully transparent, that would be a success for \mc{}, not a threat to it.

\paragraph{AV9: The proper home for this work is computer science, not cognitive science.} 
Machines are engineered artefacts, so one might expect their study to belong to the discipline that builds them. 
But cognitive science has always included computer science, alongside psychology, neuroscience, linguistics, philosophy and anthropology \citep{thagard2005mind}. 
Placing \mc{} within it does not move the work away from computer science. 
Similar to AV7, it acts as a focal point for the convergence of some aspects of computer science with other disciplines, especially those dealing with cognition in opaque systems. 

\paragraph{AV10: Studying machines as cognisers feeds hype and/or confusion.} 
Framing machines as subjects of cognitive science might lend credibility to inflated capability claims, or invite premature conclusions about, for example, moral status \citep{narayanan2024snakeoil}. 
Hype thrives on unvalidated measurement, ill-defined terms, and level-crossing claims---precisely what principles P1, P2, and P10 address. 
Principled, rigorous measurement helps to scientifically separate empirical results about processes from questions that require further conceptual work (e.g., consciousness, moral status). 
    
\end{appendices}

\end{document}